\pdfoutput=1
\documentclass[10pt,letterpaper]{article}
\usepackage[T1]{fontenc}
\usepackage[utf8]{inputenc}
\usepackage[margin=1in,headheight=14pt,headsep=18pt,footskip=25pt]{geometry}
\usepackage{microtype}
\usepackage{amsmath,amsthm,mathtools}
\usepackage{newtxtext,newtxmath}
\usepackage{graphicx,booktabs,enumitem}
\usepackage[font=small,labelfont=bf]{caption}
\usepackage[round,authoryear]{natbib}
\usepackage{xcolor}
\definecolor{linkblue}{RGB}{24,58,93}
\usepackage{tikz}
\usetikzlibrary{arrows.meta,positioning,calc}
\usepackage{titletoc}
\usepackage[colorlinks=true,linkcolor=linkblue,citecolor=linkblue,urlcolor=linkblue,bookmarksnumbered=true,pdfauthor={Wei Huang, Mingyuan Bai, Atsushi Nitanda, Taiji Suzuki},pdftitle={Transformers Learn to Optimize In-Context Harnesses}]{hyperref}
\usepackage[nameinlink,noabbrev,capitalize]{cleveref}
\usepackage{fancyhdr}
\usepackage{placeins}
\usepackage{needspace}
\setlist[enumerate]{leftmargin=1.8em,itemsep=3pt,topsep=4pt}
\setlist[itemize]{leftmargin=1.5em,itemsep=3pt,topsep=4pt}
\newtheorem{theorem}{Theorem}[section]
\newtheorem{proposition}[theorem]{Proposition}
\newtheorem{lemma}[theorem]{Lemma}
\newtheorem{corollary}[theorem]{Corollary}
\theoremstyle{remark}\newtheorem{remark}[theorem]{Remark}
\crefname{theorem}{Theorem}{Theorems}
\crefname{proposition}{Proposition}{Propositions}
\crefname{lemma}{Lemma}{Lemmas}
\crefname{corollary}{Corollary}{Corollaries}
\crefname{remark}{Remark}{Remarks}
\newcommand{\R}{\mathbb R}
\newcommand{\E}{\mathbb E}
\newcommand{\SPD}{\mathbb S_{++}}
\newcommand{\tr}{\operatorname{Tr}}
\newcommand{\rank}{\operatorname{rank}}
\newcommand{\range}{\operatorname{range}}
\newcommand{\spec}{\operatorname{spec}}
\newcommand{\Span}{\operatorname{span}}
\newcommand{\diag}{\operatorname{diag}}
\newcommand{\norm}[1]{\left\lVert#1\right\rVert}
\newcommand{\ip}[2]{\left\langle #1,#2\right\rangle}
\newcommand{\wb}{\bar w_\omega}
\newcommand{\Sig}{\Sigma_\omega}
\newcommand{\wo}{w_\omega}
\newcommand{\Fo}{F_\omega}
\newcommand{\RR}{\mathcal R}
\newcommand{\Had}{\theta^{\mathrm{ad}}}
\newcommand{\Hhist}{\mathcal H}

\newcommand{\kmis}{\kappa_{\mathrm{mis}}}

\begin{document}
\begin{center}
\vspace*{9pt}
{\LARGE\bfseries Transformers Learn to Optimize In-Context Harnesses\par}
\vspace{12pt}
{\large Wei Huang$^{1,2}$\qquad Mingyuan Bai$^{3,1}$\qquad Atsushi Nitanda$^{3,4}$\qquad Taiji Suzuki$^{5,1}$\par}
\vspace{6pt}
{\small $^1$RIKEN Center for Advanced Intelligence Project, Japan\quad
$^2$The Institute of Statistical Mathematics, Japan\\[1pt]
$^3$Centre for Frontier AI Research, A*STAR, Singapore\quad
$^4$Nanyang Technological University, Singapore\\[1pt]
$^5$The University of Tokyo, Japan\par}
\vspace{15pt}
\end{center}
\begin{abstract}
\noindent Automated harness optimization improves frozen language models by
revising the program around the model from execution feedback. Can a
Transformer learn such a revision rule? We study in-context harnesses
(ICHs): the harness is the set of demonstrations placed before each query
of a frozen in-context learner, the executor. A Transformer proposer writes
each new context from the previous contexts and their execution traces,
and the context it proposes is executed next, so its trace feeds the
following round. For a pretrained linear-attention executor for linear
regression, we prove two results. First, a one-layer linear-attention
proposer can be trained in this closed loop one round at a time: gradient
flow on its query and key weights converges globally and exponentially in
every round, using only recorded traces, and the trained loop attains the
accelerated Chebyshev rate in the number of evaluations without being told
the spectrum. Second, trained layers added to every round read how earlier revisions changed the executor's predictions and adapt each harness to its task without further evaluations. Under a spectral condition on these observed effects, enough depth brings the expected loss close to that of the best harness in the evaluated span of each task, and the loop keeps the accelerated rate. As a consequence, harness optimization corrects the bias
of the frozen executor under covariate shift, which more demonstrations do
not remove, at a cost in evaluations only. Controlled experiments support these results.
\end{abstract}

\section{Introduction}\label{sec:intro}
Harness optimization has become an effective way to improve large language model (LLM) systems without retraining the model. Such a system is determined not only by its weights but also by the external program that organizes the model's context, memory, tools, and execution, commonly called its \emph{harness}; agent architectures make this dependence explicit through reasoning--action loops, feedback-informed memory, and interfaces to the environment \citep{sumers2024,yao2023,shinn2023,yang2024}. Revising the harness automatically from execution feedback now yields substantial gains while the model stays frozen. Reflective prompt evolution can outperform reinforcement learning with far fewer rollouts \citep{agrawal2026}, and Meta-Harness, which searches over harness code using archived candidates and execution traces, improves text classification, mathematical reasoning, and agentic coding, in some cases beyond the best hand-engineered harnesses \citep{lee2026}. Harness Learning goes further and trains a proposer to revise a frozen executor's harness from the performance of its edits \citep{zhang2026harness}. These successes motivate a question about learning, not only about search: 

\emph{Can a Transformer learn a harness-revision rule whose use on new tasks provably improves the executor's performance?}

We study this question for \emph{in-context harnesses} (ICHs). In our model, an ICH is an external program with a fixed invocation structure and an editable demonstration context supplied to a frozen executor. The editable object is therefore neither the executor's weights nor arbitrary executable code. It is the context configuration through which the program controls the executor's behavior. This restricted family retains the defining separation between a frozen model and an externally optimized harness, while connecting directly to the theory of in-context learning (ICL).

The distinction from the ICL problem we build on is important. Existing theory explains how a trained Transformer uses a given set of demonstrations to solve a task, including how linear attention implements a preconditioned gradient step \citep{vonoswald2023,ahn2023,zhang2024}. Here that Transformer becomes the \emph{executor}, and its weights remain fixed. A separate Transformer, the \emph{proposer}, learns to construct better demonstrations by observing the executor's responses to previous contexts. Thus the context is no longer only the input to an in-context learner; it is the external state that the proposer actively modifies. The learned object is a revision rule, while the optimized object at deployment is a task-specific harness.

Harness optimization already has theoretical foundations, but existing analyses take the revision procedure as given. They study how decomposition and guidance shape execution trajectories, the approximation, generalization, and optimization limits of context and control harnesses, and statistical guarantees for selecting and admitting candidates \citep{wang2026,gan2026,liu2026ssr,wei2026}; black-box prompt optimization is likewise analyzed for a prescribed zeroth-order method \citep{zhan2024}. The closest learning result, in-context policy optimization, trains a Transformer to match expert policy-optimization trajectories \citep{yu2026}. None of these asks whether the revision rule itself can be learned from execution feedback alone. We address this question by training a Transformer proposer directly on the task loss computed from recorded execution traces, with neither expert trajectories nor access to the executor's weights.

Concretely, we use the trained one-layer linear-attention executor of in-context linear regression \citep{zhang2024}. Its prediction is linear in a single summary of the demonstrations, taken through a preconditioner that is fixed by pretraining and hidden from the proposer. Every harness is evaluated on the same finite set of queries, and the proposer receives the queries, predictions, and labels, but neither the executor's weights nor derivatives through its computation. Because the response is linear, the loss of any combination of evaluated harnesses follows from these predictions without another executor call, which gives a training objective computed from the traces alone.

Within this model, a one-layer linear-attention proposer runs a closed loop: in each round it proposes the next harness from the history, the executor runs it, and the resulting trace joins the history. Further attention layers, added to every round, read how the earlier revisions changed the executor's predictions and adapt the harness to the task.

Our main contributions are as follows.
\begin{itemize}
\item We prove that a one-layer linear-attention proposer can be trained in this closed loop round by round, by gradient flow on its query and key parameters and from recorded traces alone: under an initialization condition and with no rank condition, every round converges to a global minimum at an exponential rate. With every round at its optimum, the executed ICHs attain the best risk of a revision rule shared by all tasks, and hence the accelerated Chebyshev rate in the number of ICH evaluations, without being told the spectrum (\cref{thm:training}).
\item We show that trained layers added to every round adapt each ICH to its task without further evaluations. For a fixed history, their optimal risk approaches the task-adaptive span optimum as depth grows, under a span condition alone; under a spectral condition on the observed effects, the gap in risk decays exponentially in depth, and the loop keeps the Chebyshev rate (\cref{thm:refinement}).
\item We show that harness optimization corrects a frozen executor under covariate shift. The task's own examples are then in general a biased context, however many there are; for noiseless labels, the trained loop drives the expected evaluation loss to zero at the Chebyshev rate, and the shift is paid only in ICH evaluations (\cref{thm:shift}).
\item We test these predictions in controlled experiments (\cref{sec:experiments}): the rounds of the loop train as predicted, the one-layer loop needs fewer evaluations than Chebyshev iteration without being told the spectrum, with trained layers added to every round the loop follows the task-adaptive optimum and needs fewer evaluations still, and under increasing shift the loop keeps removing the bias while only its number of evaluations grows.
\end{itemize}

\section{Related Work}\label{sec:related}
\subsection{Harness systems and theories of harness evolution}
Language-model pipeline optimization and agent design provide the systems background. DSPy optimizes declarative model pipelines, Automated Design of Agentic Systems searches over agent implementations, Trace uses execution traces and rich feedback, and GEPA revises prompts through trajectory reflection \citep{khattab2024,hu2025,cheng2024,agrawal2026}. The harness terminology also appears in modular gaming agents and agentic program repair \citep{zhang2025gaming,maddila2026}. Meta-Harness gives a proposer access to prior harness code, scores, and traces; Harness Learning trains a proposer from revised-harness performance while freezing the executor \citep{lee2026,zhang2026harness}. For program generation, HERO revises prompts using the execution outcomes of successful and failed programs under the current prompt, adopting a candidate only if it beats its parent on shared instances \citep{lu2026hero}. This raises a question central to our work: what can a proposer identify about the effect of future edits from the responses to past ones? Observability-driven evolution, retrospective feedback, and stored experience offer related mechanisms \citep{lin2026,pan2026,huang2026}. These systems motivate our executor--proposer separation; learning to revise a frozen model's harness is not itself a new empirical proposal of this paper.
Existing harness theory addresses several different questions. \citet{wang2026} analyze how decomposition and guidance shape execution trajectories, including over-decomposition and over-pruning. \citet{gan2026} distinguish context and control harnesses and study approximation, generalization, and optimization errors; in particular, persistent update bias can leave a positive optimization floor under their dynamical assumptions. Successive Scale Racing gives evidence-coverage and conditional single-round candidate-selection guarantees, rather than convergence across all evolution rounds \citep{liu2026ssr}. \citet{wei2026} give conditional stability, retention, and fresh-validation admission guarantees. These results already go beyond the analysis of fixed harnesses; our focus is different: parameter training of a concrete Transformer proposer and the optimization performance of the resulting revision rule.

\subsection{Prompt and demonstration optimization}
Many methods optimize what a frozen model sees. Demonstrations are retrieved by similarity \citep{liu2022examples}, by a learned retriever \citep{rubin2022}, or by a reinforcement-learning policy \citep{zhang2022active}, or compiled in declarative pipelines \citep{khattab2024}; instructions are generated and selected \citep{zhou2023ape}, edited along natural-language ``gradients'' \citep{pryzant2023}, or proposed from a history of scored candidates \citep{yang2024opro}. Context Language Models go further: the model edits its own context as a file and can be trained to do so with online reinforcement learning \citep{shao2026clm}. Existing theory analyzes prescribed procedures, such as zeroth-order black-box prompt tuning \citep{zhan2024} and prompt optimization relative to fine-tuning \citep{trivedi2025}. Our proposer likewise reads a history of evaluated contexts, as in OPRO, and is trained, as in CLMs, but it revises the context of a separate frozen executor, and we analyze both its training and the guarantee of the learned rule. Black-box machine teaching also queries a learner to choose examples \citep{liu2018}; here the executor never changes, and only its in-context prediction is steered.

\subsection{In-context learning theory and learned optimizers}
Our executor comes from the theory of in-context learning. Trained Transformers learn simple function classes in context \citep{garg2022} and, on linear regression, implement gradient descent, ridge regression, or preconditioned gradient steps \citep{akyurek2023,vonoswald2023,ahn2023}; for one linear-attention layer, one gradient step is optimal and is reached by gradient flow \citep{mahankali2024,zhang2024}. Further work covers softmax training dynamics \citep{huang2024convergence,chen2024}, algorithm selection \citep{bai2023}, generalization and task complexity \citep{li2023algorithms,wu2024}, nonlinear features \citep{kim2024,oko2024}, and multi-step optimization \citep{fu2024,gatmiry2024}. In all of these, the trained Transformer is the in-context learner. We keep the executor of \citet{zhang2024} fixed and train a second Transformer that constructs its demonstrations. The learned object is thus an optimizer over contexts, akin to learned optimizers \citep{andrychowicz2016,maheswaranathan2021,sucker2025} but acting through a frozen model on execution traces alone.

The update rules it learns are classical: the one-layer loop learns a fixed polynomial, momentum-type rule, the adaptive benchmark is conjugate residual, and our rates are Chebyshev bounds \citep{hestenes1952,saad2003,nesterov2004,arjevani2016}. The polynomial rule that is optimal on average over a distribution of spectra, and its momentum form, are studied by \citet{pedregosa2020}; here the average is weighted by the energy of the labels, and the rule is learned from traces. We do not claim these algorithms as new; our contribution is to learn them from execution traces with a Transformer proposer. The closest theory is In-Context Policy Optimization \citep{yu2026}, which trains on expert policy-optimization trajectories by matching next-step logits. We instead train on the task loss of the proposed harness, which recorded predictions determine exactly, without expert supervision; the two sets of guarantees are complementary. Test-time training adapts parameters or hidden states from self-supervised feedback \citep{sun2020,sun2025}; here both networks are frozen at deployment, only the harness changes, and feedback comes from labeled evaluation traces.

\section{Problem Setup}\label{sec:model}

\subsection{Notation}\label{sec:notation}
We write $\omega$ for a task and $\E_\omega$ for the expectation over tasks. For vectors $u,v$, $\ip{u}{v}$ is the Euclidean inner product and $\norm{v}$ the Euclidean norm. For a matrix $A$, $\norm{A}_{\rm op}$ is the operator norm, $A^+$ the Moore--Penrose pseudoinverse, $\range A$ the column space, and $\tr(A)$ the trace; for symmetric matrices, $\lambda_{\min}(A)$ is the smallest eigenvalue and $A\succeq B$ means that $A-B$ is positive semidefinite. We write $\SPD^d$ for the set of $d\times d$ symmetric positive definite matrices and $I_d$ for the identity. Throughout, $d$ is the input dimension, $N$ the number of demonstrations in a harness, $n$ the number of evaluation examples per task, $T$ the number of harness evaluations per task, that is, the number of rounds, and $M$ the number of training tasks.

\subsection{In-context harness learning}\label{sec:ich}
\paragraph{In-context harnesses.}
We consider a harness that acts only through the executor's context. Its editable part is a set of $N$ demonstrations placed before each query,
\[
D=\{(\bar x_i,\bar y_i)\}_{i=1}^N,\qquad \bar x_i\in\R^d,\quad \bar y_i\in\R.
\]
We call this an \emph{in-context harness} (ICH) and use $D$ as shorthand for it. The bars distinguish demonstrations from queries and their labels, which we write $x$ and $y$. The invocation structure is fixed and only $D$ is revised, so this is a restricted harness family, not a model of arbitrary program synthesis. On a query $x$, the frozen executor $E_\phi$, with weights $\phi$, takes the demonstrations $D$ followed by $x$ as its context, and its output is the prediction of the harness:
\[
\widehat y_D(x):=E_\phi(D,x).
\]

\paragraph{Execution feedback.}
A task $\omega$ supplies a fixed evaluation set $\{(x_k,y_k)\}_{k=1}^n$, reused to evaluate every candidate harness \citep{lee2026}. These $n$ evaluation examples are distinct from the $N$ editable demonstrations. Let $X\in\R^{n\times d}$ have rows $x_k^\top$, let $y\in\R^n$ contain the labels, and set
\begin{equation}\label{eq:sigma}
\Sig=\frac1nX^\top X\in\R^{d\times d}.
\end{equation}
One \emph{harness evaluation} runs the executor on all $n$ queries and returns the trace
\begin{equation}\label{eq:trace}
Z(D)=\{(x_k,\widehat y_D(x_k),y_k)\}_{k=1}^n.
\end{equation}
The feedback contains the queries, predictions, and labels, but neither the weights nor derivatives through the executor. A harness is scored by its squared loss on the evaluation set, the \emph{evaluation loss} $\widehat L_\omega(D)=\frac1{2n}\sum_{k=1}^n(\widehat y_D(x_k)-y_k)^2$, which the trace determines.

\paragraph{Learning to optimize harnesses.}
A proposer with parameters $\psi$ maps the execution history to a revised harness:
\begin{equation}\label{eq:proposer}
D_{t+1}=\Pi_\psi(\Hhist_t),\qquad \Hhist_t=\{(D_i,Z(D_i))\}_{i=0}^t,
\end{equation}
where $D_0$ has zero labels, so that its trace supplies the queries and labels of the evaluation set. The proposer is trained across tasks; at deployment its weights and the executor's weights are fixed, while the task-specific harness changes \citep{lee2026,zhang2026harness}. We call this problem \emph{in-context harness learning}: from execution traces alone, the proposer must learn a revision rule that lowers the loss of a new task's harness as evaluations accumulate. We keep three resources separate: $M$ training tasks, $n$ evaluation examples per task, and $T$ harness evaluations per task.

\subsection{Linear-attention executor and proposer}\label{sec:architecture}
Both the executor and the proposer are one-layer linear-attention Transformers: the executor is pretrained and then frozen, and the proposer is the trained component. \Cref{sec:refinement} later adds refinement layers to the proposer.

\paragraph{Frozen executor.}
The executor is a single linear-attention layer trained on in-context linear regression and then frozen. It implements one step of preconditioned gradient descent on the in-context least-squares objective \citep{vonoswald2023,ahn2023,zhang2024}. With $\widehat L_{\mathrm{ICL}}(w)=\frac1{2N}\sum_{i=1}^N(\ip{w}{\bar x_i}-\bar y_i)^2$ for $w\in\R^d$ and $w_0=0$, the executor map $E_\phi$ of \cref{sec:ich} takes the explicit form
\begin{equation}\label{eq:executor}
\widehat y_D(x)=E_\phi(D,x)=\ip{w_1}{x},\qquad
w_1=w_0-\Gamma\nabla\widehat L_{\mathrm{ICL}}(w_0)=\Gamma\frac1N\sum_{i=1}^N \bar y_i \bar x_i,
\end{equation}
where the preconditioner $\Gamma\in\SPD^d$ is fixed by pretraining; the weights $\phi$ enter the prediction only through $\Gamma$. Equivalently,
$\widehat y_D(x)=N^{-1}\sum_i(x^\top\Gamma \bar x_i)\bar y_i$: the query attends to each demonstration input through $\Gamma$ and aggregates the labels. For example, gradient-flow pretraining from a suitable initialization on noiseless prompts with inputs drawn from $\mathcal N(0,\Sigma_{\mathrm{pre}})$, $\Sigma_{\mathrm{pre}}\in\R^{d\times d}$, and $w\sim\mathcal N(0,I_d)$ yields
\[
\Gamma=\left((1+N^{-1})\Sigma_{\mathrm{pre}}+N^{-1}\tr(\Sigma_{\mathrm{pre}})I_d\right)^{-1}
\]
\citep[Theorem 4]{zhang2024}. The proposer knows the form of \eqref{eq:executor}, but can neither read $\Gamma$ nor differentiate through the executor.

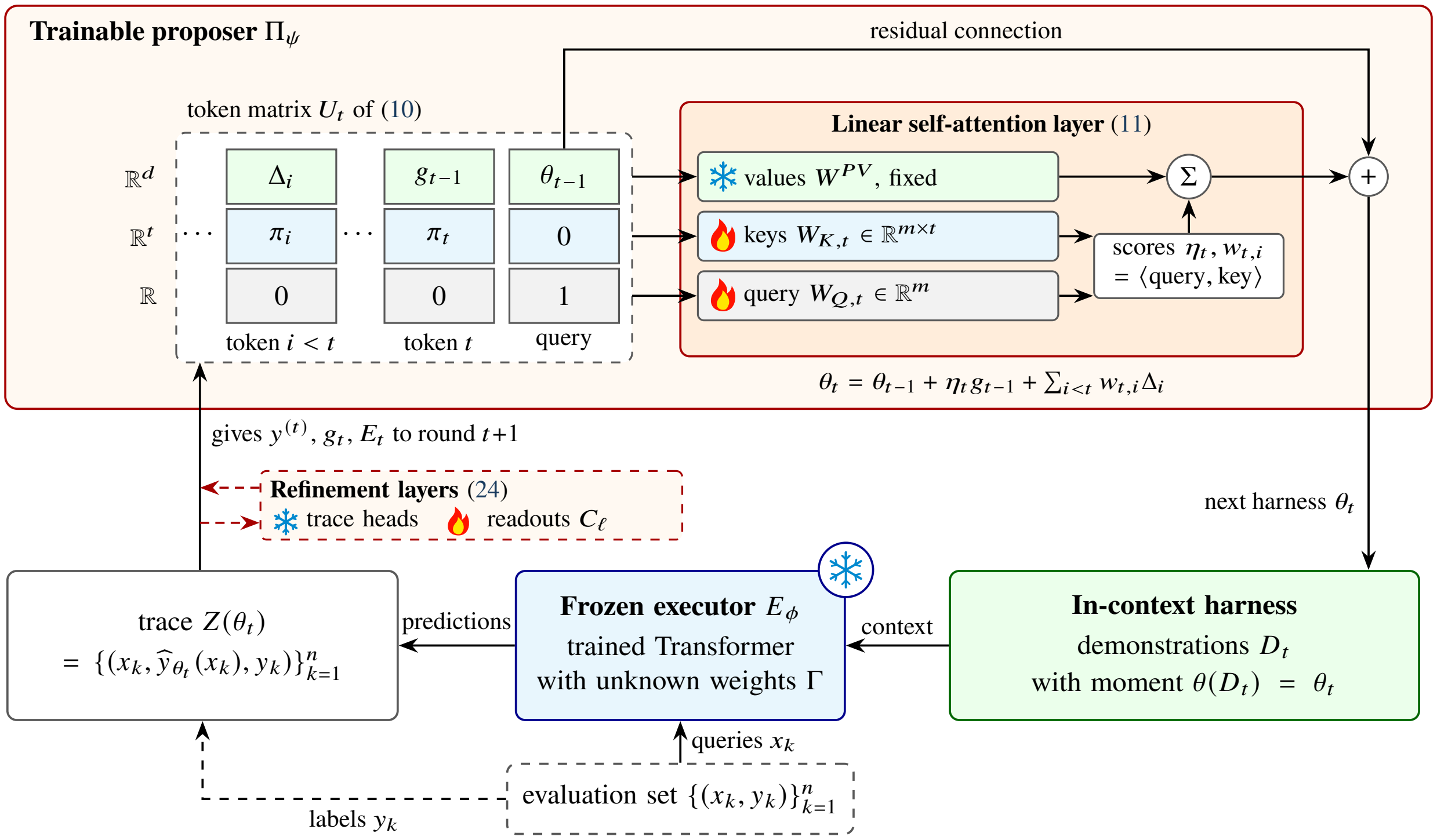
\begin{figure}[t]
\centering
\begin{tikzpicture}[
  font=\small,
  box/.style={draw, rounded corners=3pt, align=center, inner sep=5pt, line width=0.7pt, minimum height=1.7cm},
  cell/.style={draw=gray!70!black, minimum width=1.25cm, minimum height=0.62cm, inner sep=1pt, line width=0.6pt},
  wbox/.style={draw=gray!70!black, rounded corners=2pt, minimum height=0.56cm, text width=3.9cm, align=left, inner sep=3pt, line width=0.6pt, font=\footnotesize},
  hd/.style={draw, rounded corners=3pt, align=center, inner sep=5pt, line width=0.7pt, minimum height=1.55cm, text width=5.8cm},
  arr/.style={-{Stealth[length=2.2mm]}, line width=0.7pt},
  lab/.style={font=\footnotesize, align=center},
  badge/.style={circle, fill=white, line width=0.7pt, minimum size=0.62cm, inner sep=0pt},
  fire/.pic={
    \fill[red!85!orange] (0,-0.22) .. controls (-0.19,-0.22) and (-0.22,-0.04) .. (-0.12,0.07)
      .. controls (-0.08,0.12) and (-0.05,0.14) .. (-0.06,0.25) .. controls (0.05,0.17) and (0.07,0.09) .. (0.05,0.03)
      .. controls (0.09,0.06) and (0.12,0.09) .. (0.12,0.14) .. controls (0.21,0.03) and (0.19,-0.22) .. (0,-0.22) -- cycle;
    \fill[yellow!90!orange] (0,-0.2) .. controls (-0.1,-0.2) and (-0.12,-0.1) .. (-0.05,-0.02)
      .. controls (-0.02,0.01) and (-0.01,0.04) .. (-0.01,0.08) .. controls (0.05,0.03) and (0.1,-0.05) .. (0.08,-0.12)
      .. controls (0.06,-0.18) and (0.04,-0.2) .. (0,-0.2) -- cycle;
  },
  snow/.pic={
    \foreach \a in {90,150,...,450} {
      \draw[cyan!70!blue, line width=0.75pt, line cap=round] (0,0) -- (\a:0.2);
      \draw[cyan!70!blue, line width=0.6pt, line cap=round] (\a:0.12) -- ++(\a+45:0.06);
      \draw[cyan!70!blue, line width=0.6pt, line cap=round] (\a:0.12) -- ++(\a-45:0.06);
    }
  }
]
\draw[rounded corners=4pt, draw=red!65!black, fill=orange!5, line width=0.7pt] (-0.15,-1.55) rectangle (16.12,3.05);
\node[anchor=north west] at (0,3.0) {\textbf{Trainable proposer} $\Pi_\psi$};
\draw[dashed, rounded corners=3pt, draw=gray!70!black, fill=white, line width=0.6pt] (1.8,-1.02) rectangle (7.0,1.6);
\node[lab, anchor=west] at (1.8,1.85) {token matrix $U_t$ of \eqref{eq:tokens}};
\node[cell, fill=green!8] (d1) at (3.0,1.1) {$\Delta_i$};
\node[cell, fill=cyan!8] (e1) at (3.0,0.42) {$\pi_i$};
\node[cell, fill=gray!10] (c1) at (3.0,-0.26) {$0$};
\node[cell, fill=green!8] (d2) at (4.8,1.1) {$g_{t-1}$};
\node[cell, fill=cyan!8] (e2) at (4.8,0.42) {$\pi_t$};
\node[cell, fill=gray!10] (c2) at (4.8,-0.26) {$0$};
\node[cell, fill=green!8] (d3) at (6.225,1.1) {$\theta_{t-1}$};
\node[cell, fill=cyan!8] (e3) at (6.225,0.42) {$0$};
\node[cell, fill=gray!10] (c3) at (6.225,-0.26) {$1$};
\node at (2.07,0.42) {$\cdots$};
\node at (3.9,0.42) {$\cdots$};
\node[lab] at (3.0,-0.79) {token $i<t$};
\node[lab] at (4.8,-0.79) {token $t$};
\node[lab] at (6.225,-0.79) {query};
\node[lab, anchor=east] at (1.7,1.1) {$\R^d$};
\node[lab, anchor=east] at (1.7,0.42) {$\R^{t}$};
\node[lab, anchor=east] at (1.7,-0.26) {$\R$};
\draw[rounded corners=3pt, draw=red!65!black, fill=orange!14, line width=0.7pt] (7.55,-0.95) rectangle (14.65,1.95);
\node[lab] at (11.1,1.68) {\textbf{Linear self-attention layer} \eqref{eq:network}};
\node[wbox, fill=green!8] (val) at (9.805,1.1) {\hspace{0.42cm}values $W^{PV}$, fixed};
\node[wbox, fill=cyan!8] (key) at (9.805,0.42) {\hspace{0.42cm}keys $W_{K,t}\in\R^{m\times t}$};
\node[wbox, fill=gray!10] (qry) at (9.805,-0.26) {\hspace{0.42cm}query $W_{Q,t}\in\R^{m}$};
\pic[scale=0.8] at ([xshift=0.3cm]val.west) {snow};
\pic[scale=0.8] at ([xshift=0.3cm]key.west) {fire};
\pic[scale=0.8] at ([xshift=0.3cm]qry.west) {fire};
\node[draw=gray!70!black, rounded corners=2pt, fill=white, align=center, inner sep=3pt, line width=0.6pt, font=\footnotesize, text width=1.95cm] (score) at (13.35,0.08) {scores $\eta_t,w_{t,i}$\\ $=\ip{\text{query}}{\text{key}}$};
\node[circle, draw=gray!70!black, fill=white, inner sep=0pt, minimum size=0.5cm, line width=0.6pt] (sum) at (13.35,1.1) {$\Sigma$};
\node[circle, draw=gray!70!black, fill=white, inner sep=0pt, minimum size=0.44cm, line width=0.6pt] (add) at (15.4,1.1) {$+$};
\draw[arr] (7.0,1.1) -- (val.west);
\draw[arr] (7.0,0.42) -- (key.west);
\draw[arr] (7.0,-0.26) -- (qry.west);
\draw[arr] (val.east) -- (sum.west);
\draw[arr] (key.east) -- (key.east -| score.west);
\draw[arr] (qry.east) -- (qry.east -| score.west);
\draw[arr] (score.north) -- (sum.south);
\draw[arr] (sum.east) -- (add.west);
\draw[arr] (d3.north) -- (6.225,2.55) -- node[lab, above]{residual connection} (15.4,2.55) -- (add.north);
\node[lab] at (11.1,-1.26) {$\theta_t=\theta_{t-1}+\eta_tg_{t-1}+\sum_{i<t}w_{t,i}\Delta_i$};
\node[box, fill=green!8, draw=green!40!black, text width=5cm] (harn) at (13.3,-4.25)
  {\textbf{In-context harness}\\[2pt] demonstrations $D_t$\\[1pt] with moment $\theta(D_t)=\theta_t$};
\node[box, fill=cyan!8, draw=blue!55!black, text width=3.4cm] (exec) at (7.55,-4.25)
  {\textbf{Frozen executor} $E_\phi$\\[2pt] trained Transformer\\ with unknown weights $\Gamma$};
\node[badge, draw=blue!55!black] (sb) at (exec.north east) {};
\pic at (sb) {snow};
\node[box, draw=gray!70!black, text width=4.1cm] (trace) at (2.1,-4.25)
  {trace $Z(\theta_t)$\\[2pt] $=\{(x_k,\widehat y_{\theta_t}(x_k),y_k)\}_{k=1}^n$};
\node[box, draw=gray!70!black, dashed, minimum height=0.8cm, text width=3.6cm] (eval) at (7.55,-6.0)
  {evaluation set $\{(x_k,y_k)\}_{k=1}^n$};
\draw[arr] (add.south) -- node[lab, left, pos=0.82]{next harness $\theta_t$} (add.south |- harn.north);
\draw[arr] (harn) -- node[lab, above]{context} (exec);
\draw[arr] (exec) -- node[lab, above]{predictions} (trace);
\draw[arr] (eval) -- node[lab, right]{queries $x_k$} (exec);
\draw[arr, dashed] (eval.west) -| node[lab, pos=0.25, below]{labels $y_k$} (trace.south);
\node[draw=red!65!black, dashed, rounded corners=2pt, fill=orange!5, inner sep=3pt, line width=0.6pt, font=\footnotesize, align=left, text width=4.6cm, anchor=west] (ref) at (2.75,-2.65) {\textbf{Refinement layers} \eqref{eq:refine}\\ \hspace*{0.42cm}trace heads\hspace{0.78cm}readouts $C_\ell$};
\pic[scale=0.7] at ([xshift=0.3cm,yshift=-0.19cm]ref.west) {snow};
\pic[scale=0.7] at ([xshift=2.27cm,yshift=-0.19cm]ref.west) {fire};
\draw[arr] (2.07,0 |- trace.north) -- node[lab, right, pos=0.66]{gives $y^{(t)}$, $g_t$, $E_t$ to round $t{+}1$} (2.07,-1.02);
\draw[arr, densely dashed, draw=red!65!black] (2.07,-2.85) -- (ref.west |- 0,-2.85);
\draw[arr, densely dashed, draw=red!65!black] (ref.west |- 0,-2.45) -- (2.07,-2.45);
\end{tikzpicture}
\caption{The ICH setting and the proposer. A harness is a set of demonstrations, identified with its moment vector in $\R^d$ (green box). In round $t$ the proposer $\Pi_\psi$ reads the history $\Hhist_{t-1}$ as the token matrix $U_t$. Token $i<t$ holds a past update $\Delta_i=\theta_i-\theta_{i-1}$, and token $t$ holds the residual moment $g_{t-1}=X^\top y^{(t-1)}/n$ of the latest trace, where $y^{(j)}=y-p(\theta_j)$ are the residual labels read from the trace of $\theta_j$. Every token also holds the one-hot code $\pi_i$ of its position. The query token holds the current harness $\theta_{t-1}$ and a constant $1$. One linear self-attention layer forms the values from the directions held by the tokens (first row), the keys from the position codes (second row), and the query from the constant entry (third row). Its scores weight the directions, and the residual connection adds the result to $\theta_{t-1}$, which gives the next harness $\theta_t$, realized by any demonstration set $D_t$ with that moment. The frozen executor $E_\phi$ uses $D_t$ as its context and predicts on a fixed evaluation set, and the trace of queries, predictions, and labels enters the history of the next round. The proposer sees neither the executor's weights nor its gradients. The dashed elements are absent in \cref{sec:training}, where the trace feeds the next round directly along the black arrow. \Cref{sec:refinement} routes it through the refinement layers in the dashed box: after each execution, fixed trace heads read how the updates changed the predictions, and trained readouts recombine the updates into a refined harness $\theta_{t,L}$ \eqref{eq:refine}, without executor calls. The next round starts from it: its query token then holds $\theta_{t-1,L}$ in place of $\theta_{t-1}$, and $g_{t-1}$ is the residual moment of $\theta_{t-1,L}$. The flame marks trained weights, and the snowflake fixed or frozen ones.}\label{fig:setting}\label{fig:proposer}
\end{figure}

\paragraph{Harness statistic.}
The executor depends on $D$ only through its demonstration moment:
\begin{equation}\label{eq:moment}
\theta=\theta(D):=\frac1N\sum_{i=1}^N \bar y_i \bar x_i\in\R^d,
\qquad \widehat y_\theta(x)=\ip{\Gamma\theta}{x}.
\end{equation}
We call $\Gamma\theta\in\R^d$ the predictor induced by the harness. Two configurations with the same moment are indistinguishable to this executor, and every $\theta\in\R^d$ is realizable, for example by replacing one demonstration of a zero-label configuration with $(N\theta,1)$. Replacing $(\bar x_j,\bar y_j)$ by $(\bar x'_j,\bar y'_j)$ changes the moment by $(\bar y'_j\bar x'_j-\bar y_j\bar x_j)/N$. We henceforth identify the editable harness with its statistic $\theta$ and index predictions, traces, and losses by it. In these terms \eqref{eq:proposer} reads $\theta_t=\Pi_\psi(\Hhist_{t-1})$ with $\Hhist_{t-1}=\{(\theta_j,Z(\theta_j))\}_{j=0}^{t-1}$: the proposer's output $\theta_t$ is the harness executed in round $t$, and its trace enters the history of the next round. The history starts from the empty harness $\theta_0=0$, realized by zero labels, whose trace $Z(0)$ supplies the queries and labels of the evaluation set; this evaluation is not counted in $t$. The demonstrations may be actively edited real-valued examples; they need not be independent samples from the task. \Cref{fig:setting} summarizes the resulting setting.

\paragraph{Prediction vectors and losses.}
For a harness with moment $\theta$, the trace \eqref{eq:trace} has prediction vector
\begin{equation}\label{eq:predictionvec}
p(\theta)=\bigl(\widehat y_\theta(x_1),\ldots,\widehat y_\theta(x_n)\bigr)^\top=X\Gamma\theta\in\R^n.
\end{equation}
Computing $p(\theta)$ does not in general expose the harness-space gradient $\Gamma X^\top(p(\theta)-y)/n\in\R^d$.

Let $y_\parallel=XX^+y\in\R^n$ be the projection of the labels onto $\range X$, and set $C_\omega=\norm{y-y_\parallel}^2/(2n)$. We distinguish the observable squared loss from its excess above the unrestricted minimum:
\begin{equation}\label{eq:loss_raw}
\widehat L_\omega(\theta)=\frac1{2n}\norm{p(\theta)-y}^2,
\qquad
\Fo(\theta)=\widehat L_\omega(\theta)-C_\omega
=\frac1{2n}\norm{p(\theta)-y_\parallel}^2.
\end{equation}
Training uses the raw loss; the task-dependent constant affects neither its gradient nor excess over the training optimum. The proposer need not compute $X^+$ or $C_\omega$. With noiseless labels $y=X\wo$, the constant is zero. The vector $\wo\in\R^d$ then denotes the underlying task, not a quantity assumed recoverable from $n<d$ examples.

A task's labels do not in general make a good demonstration configuration without optimization. If demonstrations satisfy $\bar y_i=\ip{\wo}{\bar x_i}$, then their induced predictor is $\Gamma\widehat\Sigma\wo$, where $\widehat\Sigma=N^{-1}\sum_i \bar x_i\bar x_i^\top\in\R^{d\times d}$, rather than $\wo$. A finite context and pretraining--task covariance mismatch can each leave a gap \citep{zhang2024}. The proposer changes the context to reduce this gap while the executor remains frozen.

\paragraph{Trainable proposer.}
The proposer is a one-layer linear-attention network with a residual connection, applied once per round (\cref{fig:proposer}). In round $t$ it reads the history $\Hhist_{t-1}$ and outputs the harness $\theta_t$ that is executed next, so there is one harness per round and its trace is the only new feedback. From the trace of an executed harness $\theta_j$ the proposer reads the residual labels and their moment,
\begin{equation}\label{eq:residual_labels}
y^{(j)}=y-p(\theta_j)\in\R^n,\qquad g_j=\frac1nX^\top y^{(j)}\in\R^d,
\end{equation}
so that $y^{(0)}=y$ and $g_0=X^\top y/n$ come from the initial trace $Z(0)$. The residual moment $g_j$ is itself a harness: when $N=n$, it is the demonstration set whose inputs are the evaluation queries and whose labels are the current errors. By \eqref{eq:predictionvec} the executor's response to it is $p(g_j)=X\Gamma X^\top y^{(j)}/n$, which is not known until a harness containing $g_j$ has been executed. For $i\ge1$ let $\Delta_i=\theta_i-\theta_{i-1}\in\R^d$ be the update made in round $i$. Its effect on the predictions is observed as soon as $\theta_i$ is executed:
\begin{equation}\label{eq:effect}
E_i:=p(\Delta_i)=y^{(i-1)}-y^{(i)}\in\R^n.
\end{equation}
In round $t\ge1$ the history is presented to the proposer as $t$ tokens, followed by a query token. Token $i<t$ holds the past update $\Delta_i$, token $t$ holds the new residual moment $g_{t-1}$, and every token $i\le t$ holds the one-hot code $\pi_i\in\R^t$ of its position among the $t$ tokens. The query token carries $\theta_{t-1}$ and a constant $1$ that marks it as the query, and the tokens form the matrix
\begin{equation}\label{eq:tokens}
U_t=\begin{bmatrix}\Delta_1&\cdots&\Delta_{t-1}&g_{t-1}&\theta_{t-1}\\[2pt] \pi_1&\cdots&\pi_{t-1}&\pi_t&0\\[2pt] 0&\cdots&0&0&1\end{bmatrix}\in\R^{(d+t+1)\times(t+1)}.
\end{equation}
The proposer is one linear self-attention layer with a residual connection:
\begin{equation}\label{eq:network}
f_\psi(U_t)=U_t+W^{PV}U_t\,U_t^\top W^{KQ}_tU_t,\qquad
W^{PV}=\begin{bmatrix}I_d&0&0\\0&0&0\\0&0&0\end{bmatrix},\qquad
W^{KQ}_t=\begin{bmatrix}0\\ W_{K,t}^\top\\ 0\end{bmatrix}W_{Q,t}\begin{bmatrix}0&0&1\end{bmatrix},
\end{equation}
where the blocks follow the three blocks of rows of $U_t$, so that both matrices are square of size $d+t+1$. The next harness is read from the query token: $\theta_t$ is the first $d$ entries of the last column of $f_\psi(U_t)$. The layer changes nothing else. The history tokens have a zero in the last row, so their columns are not updated, and the residual connection carries $\theta_{t-1}$ into $\theta_t$, in the same way as the residual stream carries the prediction in linear-attention models of in-context learning \citep{vonoswald2023,ahn2023}. The query is $W_{Q,t}\in\R^m$, read from the constant entry of the query token, where the width $m\ge1$ of the attention head is free. The key of token $i\le t$ is $W_{K,t}\pi_i\in\R^m$, with the key matrix $W_{K,t}\in\R^{m\times t}$. Every size in round $t$ is set by $t$, so the layer does not need to know how many rounds will follow. The keys read the position codes and not the directions, and the query token, whose position block is zero, receives no attention. The matrix $W^{PV}$ is fixed and passes on the direction held by each attended token. Only $W_{Q,t}$ and $W_{K,t}$ are trained, and both are specific to the round, because the rounds are trained one after another (\cref{sec:trainingproc}). In round $t$ the layer is applied once, and its output at the query token is
\begin{equation}\label{eq:report}
\theta_t=\theta_{t-1}+\eta_t\,g_{t-1}+\sum_{i=1}^{t-1}w_{t,i}\,\Delta_i,\qquad
w_{t,i}=\ip{W_{Q,t}}{W_{K,t}\pi_i},\quad
\eta_t=\ip{W_{Q,t}}{W_{K,t}\pi_t}.
\end{equation}
Every index $t$ here is the same round index: $\eta_t$ and $w_{t,1},\ldots,w_{t,t-1}$ are the attention scores of the query token in round $t$. The proposer runs one forward pass per round, separated by an execution of the harness, with its own parameters $\psi_t=(W_{Q,t},W_{K,t})$ in round $t$, so all trainable parameters are $\psi=(\psi_1,\ldots,\psi_{T})$. Each round adds one pair of weights, whose size does not depend on $d$ or $n$; running beyond the $T$ trained rounds requires training further rounds, or restarting the trained rounds from $\theta_T$ (\cref{app:restarts}).

The scores depend on the round and on the position of a token, and they are the same for every task. The trained layer therefore stores an update rule, as a momentum method does: a step $\eta_t$ along the current residual moment and weights $w_{t,i}$ on the earlier updates. The task enters through the directions. The residual moment $g_{t-1}$ is read from the latest trace, so every update depends on the execution feedback, and the step along it is a step of gradient descent in which the unknown preconditioner is left out: the gradient of the loss at $\theta_{t-1}$ is $-\Gamma g_{t-1}$. No parameter stores a task. This layer does not use the observed effects $E_i$; \cref{sec:refinement} adds layers that read them, and \cref{app:feedbackkeys} treats keys that read them. 

\subsection{Training procedure}\label{sec:trainingproc}
The proposer is trained on the evaluation loss of the harnesses it executes. Since $p$ is linear, the residual labels evolve as
\begin{equation}\label{eq:recursion}
y^{(t)}=y^{(t-1)}-\eta_t\,p(g_{t-1})-\sum_{i<t}w_{t,i}E_i,
\end{equation}
and the loss \eqref{eq:loss_raw} of the harness executed in round $t$ is
\begin{equation}\label{eq:trace_training_loss}
\widehat L_\omega(\theta_t)=\frac1{2n}\norm{y^{(t)}}^2,\qquad \Fo(\theta_t)=\widehat L_\omega(\theta_t)-C_\omega .
\end{equation}
Once $p(g_{t-1})$ has been recorded, every vector on the right of \eqref{eq:recursion} is known before $\theta_t$ is executed, and the scores are linear in the product $W_{K,t}^\top W_{Q,t}$, so this loss is a quadratic function of that product, computed from traces for every value of the weights. For a distribution over tasks, the risk of round $t$ is the expected loss of the $t$-th executed harness,
\begin{equation}\label{eq:risk}
\RR_t^{\rm ICH}(\psi_1,\ldots,\psi_t)=\E_\omega\Fo(\theta_t),\qquad \RR_0^{\rm ICH}=\RR_0=\E_\omega\Fo(0).
\end{equation}
We assume $\E[(1+\lambda_{\max}(\Sig\Gamma))^{2T}\norm y^2]<\infty$, which makes these risks finite. For a fixed training set $\mathcal D_M=\{\omega_i\}_{i=1}^M$, a hat denotes the same quantity with $\E_\omega$ replaced by the average over $\mathcal D_M$.

The history of round $t$ depends on the parameters of the earlier rounds, so the rounds are trained one after another: when round $t$ is trained, rounds $1,\ldots,t-1$ are frozen and their histories are data. Round $t$ is trained by full-batch gradient flow in training time $\tau\ge0$,
\begin{equation}\label{eq:gradflow}
\frac{d}{d\tau}\psi_t(\tau)=-\nabla_{\psi_t}\RR_t^{\rm ICH}(\psi_1,\ldots,\psi_{t-1},\psi_t(\tau)),
\end{equation}
or on $\widehat\RR_t^{\rm ICH}$ for a finite training set, from an initialization satisfying
\begin{equation}\label{eq:unbalanced_round}
\norm{W_{Q,t}(0)}^2-\norm{W_{K,t}(0)}_F^2\ge\delta,\qquad\delta>0.
\end{equation}
The loss \eqref{eq:trace_training_loss} is computed from traces. For each training task, round $t$ uses the traces of the earlier rounds, which give $y^{(t-1)}$ and the $E_i$, and one further evaluation, that of the harness $g_{t-1}$, which gives $p(g_{t-1})$; the loss along the whole gradient flow then follows from \eqref{eq:recursion} without further executor calls, and so do the predictions of the trained $\theta_t$, by linearity. Training all $T$ rounds therefore uses $MT$ evaluations besides the initial one of each task, and neither the executor's weights nor its derivatives. At test time, each round executes only $\theta_t$, so a task costs $T$ evaluations after the initial one. The task-dependent constant $C_\omega$ in \eqref{eq:loss_raw} does not depend on the parameters, so training requires only the observable losses.

\section{Learning to Optimize from Execution Traces}\label{sec:results}
We first show that the trained loop optimizes the harness: gradient flow solves the training problem of every round globally, although this problem is non-convex in the attention weights, and the loop attains an accelerated rate in the number of evaluations without being told the spectrum. The rule it learns is the same for every task. We then show that trained layers added to every round, which read how the earlier updates changed the executor's predictions, adapt the harness to each task. Finally, we show what this buys under covariate shift: optimizing the harness removes the bias of the frozen executor, at a cost in evaluations only. All proofs are in the appendices.

\subsection{Training and acceleration of the one-layer loop}\label{sec:training}\label{sec:finiteprotocol}\label{sec:finite_training}
The main result concerns one round of the loop in \cref{fig:proposer}: how its attention weights are trained, and how fast the executed harnesses optimize.
\begin{theorem}[One-layer closed-loop proposer]\label{thm:training}
Fix $t\le T$ and any parameters of rounds $1,\ldots,t-1$.
\begin{enumerate}
\item \emph{Training.} The risk $\RR_t^{\rm ICH}$ of round $t$ is a quadratic function of the product $W_{K,t}^\top W_{Q,t}$, and it attains its minimum $\RR_t^{\rm ICH,\star}$. Let $\lambda_+>0$ be the smallest positive eigenvalue of its Hessian with respect to this product (if the Hessian is zero, the risk is constant). Gradient flow on $\psi_t=(W_{Q,t},W_{K,t})$ from \eqref{eq:unbalanced_round} exists for every $\tau\ge0$, its parameters converge as $\tau\to\infty$, and the risk $\RR_t^{\rm ICH}(\tau)$ at time $\tau$ satisfies
\begin{equation}\label{eq:round_flowrate}
\RR_t^{\rm ICH}(\tau)-\RR_t^{\rm ICH,\star}\le e^{-2\delta\lambda_+\tau}\bigl(\RR_t^{\rm ICH}(0)-\RR_t^{\rm ICH,\star}\bigr).
\end{equation}
\item \emph{Rate in the number of evaluations.} Suppose that the positive eigenvalues of $\Sig\Gamma$ lie in $[a,b]$, $0<a<b$, for almost every task, and set $\kappa=b/a$ and $\rho=(\sqrt\kappa-1)/(\sqrt\kappa+1)$. Then $\RR_t^{\rm ICH,\star}\le\bigl(\frac{\kappa-1}{\kappa+1}\bigr)^2\RR_{t-1}^{\rm ICH}$, where $\RR_{t-1}^{\rm ICH}=\E_\omega\Fo(\theta_{t-1})$ is the risk of the harness executed in round $t-1$ under the fixed parameters. If, in addition, rounds $1,\ldots,t-1$ are at their optima, then $\RR_t^{\rm ICH,\star}\le4\rho^{2t}\RR_0$.
\end{enumerate}
\end{theorem}
Part~1 is stated round by round because the loop is closed: the harness that round $t-1$ proposes is executed, and its trace is part of what round $t$ reads. Once the earlier rounds are frozen, that history is data and the risk is quadratic in the scores of round $t$. Its minimum $\RR_t^{\rm ICH,\star}$ is then a least-squares value, explicit in second moments of the recorded traces \eqref{eq:round_min}. It is not convex in the weights themselves: $W_{Q,t}=0$, $W_{K,t}=0$ is a stationary point, which is not a minimizer whenever the round can lower the risk. Gradient flow conserves $\norm{W_{Q,t}}^2-\norm{W_{K,t}}_F^2$, so the initialization \eqref{eq:unbalanced_round} keeps the query away from zero at all times, and the convexity in the product then gives the exponential rate in the weights, as in the analysis of linear-attention training by \citet{zhang2024}. Part~1 holds verbatim for the empirical risk of any finite training set $\mathcal D_M$, as does part~1 of \cref{thm:refinement}, and \cref{app:transferproof} bounds the transfer from $M$ training tasks to new tasks for one round, with the earlier rounds fixed independently of these tasks. Parts~1 and~2 together bound the risk during training, for any parameters of the earlier rounds:
\begin{equation}\label{eq:decomposition}
\RR_t^{\rm ICH}(\tau)\le
\underbrace{\Bigl(\frac{\kappa-1}{\kappa+1}\Bigr)^2\RR_{t-1}^{\rm ICH}}_{\text{harness optimization}}
+\underbrace{e^{-2\delta\lambda_+\tau}\bigl(\RR_t^{\rm ICH}(0)-\RR_t^{\rm ICH,\star}\bigr)}_{\text{training error}}.
\end{equation}

Part~2 gives rates in the number of evaluations. The interval $[a,b]$ bounds the response modes visible through the evaluation set, and the proposer is not told it. The first bound is the rate of gradient descent with the best fixed step, for which $O(\kappa\log(1/\varepsilon))$ evaluations reach $\varepsilon\RR_0$. With the earlier rounds at their optima, $O(\sqrt\kappa\log(1/\varepsilon))$ evaluations suffice, the order of the Chebyshev and conjugate-gradient bounds. The loop then executes the best rule shared by all tasks: with every round at its optimum (\cref{thm:shared}),
\[
\RR_t^{\rm ICH}=\min_{\deg q\le t,\ q(0)=1}\ \E_\omega\frac1{2n}\norm{q\bigl(X\Gamma X^\top/n\bigr)\,y_\parallel}^2 ,
\]
the minimum over residual polynomials $q$ shared by all tasks, where the expectation is over the training distribution or its empirical counterpart. Training round by round loses nothing here, because the step along $g_{t-1}$ raises the degree of the residual polynomial by one and, with the past updates, the round reaches every residual polynomial of degree $t$ that equals one at zero. The learned rule is the same for every task; \cref{sec:refinement} adapts it to each task. Keys that also read how the earlier updates changed the predictions give every round an explicit gain (\cref{thm:gain}), but we do not know whether they accelerate this one-layer loop. The proofs are in \cref{app:trainingproof,app:optimizationproof}.

\subsection{Task adaptation through trained depth}\label{sec:refinement}
The loop of \cref{thm:training} applies the same rule to every task, and it executes each harness it proposes before it has seen that harness's trace. Once the trace is recorded, the proposer can hand over a better harness without further evaluations, additional layers can compute it, and the next round can start from it. To compare with the best possible harness, we measure harnesses in fixed coordinates. Starting from the label moment, let
\begin{equation}\label{eq:probe}
s_1=\frac1nX^\top y,\qquad s_{j+1}=\frac1nX^\top p(s_j)=\Sig\Gamma s_j,
\end{equation}
and write $S_t=[s_1,\ldots,s_t]\in\R^{d\times t}$; we call the $s_j$ \emph{probes}. Every harness that the loop executes in round $t$ lies in $\Span S_t$, and the loss of a combination $S_t\beta$, $\beta\in\R^t$, is determined by $A_t\in\R^{t\times t}$ and $c_t\in\R^t$:
\begin{equation}\label{eq:reduced_trace}
(A_t)_{jl}=\frac1n\ip{p(s_j)}{p(s_l)},\qquad
(c_t)_j=-\frac1n\ip{p(s_j)}{y},\qquad
\Fo(S_t\beta)=\Fo(0)+\beta^\top c_t+\tfrac12\beta^\top A_t\beta .
\end{equation}
A combination shared by all tasks has risk $\RR_t(\beta)=\E_\omega\Fo(S_t\beta)=\RR_0-h_t^\top\beta+\frac12\beta^\top H_t\beta$, with $H_t=\E_\omega A_t$ and $h_t=-\E_\omega c_t$, and the optimum $\RR_t^\star=\min_{\beta\in\R^t}\RR_t(\beta)$ is attained at some $\beta_t^\star$. The best harness of each task in the span,
\begin{equation}\label{eq:adaptive_benchmark}
\Had_t\in\arg\min_{\theta\in\Span S_t}\Fo(\theta),
\end{equation}
bounds every loop from below: $\E_\omega\Fo(\Had_t)\le\RR_t^{\rm ICH}$ for any parameters. We write $\RR_t^{\rm ad}=\E_\omega\Fo(\Had_t)$.

We now add $L$ layers to every round of the loop in \cref{fig:proposer}. As before, $\theta_t$ is the harness executed in round $t$; a second subscript $L$ marks the harness that the added layers hand over. Round $t$ starts from $\theta_{t-1,L}$, with $\theta_{0,L}=0$, and from its residual labels $y^{(t-1,L)}=y-p(\theta_{t-1,L})$, in place of $\theta_{t-1}$ and $y^{(t-1)}$. The layer of \cref{fig:proposer} proposes the update $\Delta_t$, the harness $\theta_t=\theta_{t-1,L}+\Delta_t$ is executed, and its trace gives the effect $E_t=p(\Delta_t)\in\R^n$. The $L$ layers then compute, from the traces alone, the harness $\theta_{t,L}$ from which round $t+1$ starts:
\[
\theta_{t-1,L}\ \xrightarrow{\ \text{\cref{fig:proposer}}\ }\ \theta_t=\theta_{t-1,L}+\Delta_t\ \xrightarrow{\ \text{execute}\ }\ E_t\ \xrightarrow{\ L\text{ layers}\ }\ \theta_{t,L} .
\]
The harness $\theta_{t,L}$ is not executed: its predictions follow from the traces because $p$ is linear, so $y^{(t,L)}$ and its moment, which the next round reads, are known. The layers work in the coordinates
\begin{equation}\label{eq:refinecoords}
\widetilde S_t=\sqrt n\Bigl[\frac{\Delta_1}{\norm{E_1}},\ldots,\frac{\Delta_t}{\norm{E_t}}\Bigr]\in\R^{d\times t},\qquad
(\widetilde A_t)_{ij}=\frac{\ip{E_i}{E_j}}{\norm{E_i}\norm{E_j}},\qquad
(\widetilde c_t)_i=-\frac{\ip{E_i}{y^{(t-1,L)}}}{\sqrt n\,\norm{E_i}},
\end{equation}
for $i,j\le t$, where a column or entry with $E_i=0$ is set to zero. Then $\Fo(\theta_{t-1,L}+\widetilde S_t\beta)=\Fo(\theta_{t-1,L})+\beta^\top\widetilde c_t+\frac12\beta^\top\widetilde A_t\beta$ for $\beta\in\R^t$, as in \eqref{eq:reduced_trace}: $\widetilde A_t\in\R^{t\times t}$ holds the cosines between the observed effects, and $\widetilde c_t\in\R^t$ is the gradient at $\theta_{t-1,L}$. Since the diagonal entries of $\widetilde A_t$ are at most one, its eigenvalues lie in $[0,t]$ for every task.

\paragraph{Refinement layers.}
The layers read $t$ update tokens and one label token. Update token $i$ holds its position code $\pi_i\in\R^t$, the $i$-th column of $\widetilde S_t$, the normalized effect $E_i/\norm{E_i}\in\R^n$, and $L+1$ scalar workspace entries; the label token holds $y^{(t-1,L)}/\sqrt n$ as a key and has a zero query, so that it is read and never written. The division by $\norm{E_i}$ is a fixed normalization of the tokens and is not trained. The layers use two kinds of linear-attention heads, each as in \eqref{eq:network}.
\begin{itemize}
\item \emph{Trace heads}, with fixed weights. Their queries and keys read the normalized effects, so the score between update tokens $i$ and $j$ is $(\widetilde A_t)_{ij}$, and the head maps a workspace vector $v\in\R^t$ to $\widetilde A_tv$. With the label token they give $\widetilde c_t$, and $\ell$ further applications give $\widetilde A_t^{\ell}\widetilde c_t$.
\item \emph{Readout heads}, with trained weights $W_{Q,\ell},W_{K,\ell}\in\R^{t\times t}$ for $\ell=0,\ldots,L-1$. Their queries and keys read the position codes, so their scores form the matrix $C_{\ell}=W_{Q,\ell}^\top W_{K,\ell}$, and their values are $\widetilde A_t^{\ell}\widetilde c_t$.
\end{itemize}
The handed-over harness is
\begin{equation}\label{eq:refine}
\theta_{t,L}=\theta_{t-1,L}+\widetilde S_t\beta_{t,L},\qquad
\beta_{t,L}=-\sum_{\ell=0}^{L-1}C_{\ell}\widetilde A_t^{\ell}\widetilde c_t .
\end{equation}
We count the added layers by their trained readouts, so depth $L$ means $L$ readouts: the attention network that computes \eqref{eq:refine} has two further layers with fixed weights, a first one that writes $\widetilde c_t$ and a last one that adds $\widetilde S_t\beta_{t,L}$ to $\theta_{t-1,L}$ (\cref{app:refinementproof}). The layers need no executor calls or matrix inversions, and their width depends on $n$, $t$, and $L$. Each round has its own readouts. They are trained after the layer of \cref{fig:proposer} in the same round, with the earlier rounds frozen, by gradient flow on $\RR_{t,L}=\E_\omega\Fo(\theta_{t,L})$, with $\RR_{0,L}=\RR_0$, over the pairs $(W_{Q,\ell},W_{K,\ell})$ from
\begin{equation}\label{eq:refine_init}
W_{Q,\ell}(0)W_{Q,\ell}(0)^\top-W_{K,\ell}(0)W_{K,\ell}(0)^\top\succeq\delta I_t,
\end{equation}
using recorded traces only. Let $\RR_{t,L}^\star$ be the infimum of $\RR_{t,L}$ over the readouts of round $t$.

\begin{theorem}[Depth-$L$ refinement]\label{thm:refinement}
Fix $t\le T$, $L\ge1$, and any parameters of rounds $1,\ldots,t-1$ and of the layer of \cref{fig:proposer} in round $t$, and let $\RR_{t-1,L}$ be the risk of $\theta_{t-1,L}$ under these parameters.
\begin{enumerate}
\item \emph{Training.} $\RR_{t,L}$ is a convex quadratic function of the readouts, and it attains its minimum $\RR_{t,L}^\star$. Let $\lambda_+>0$ be the smallest positive eigenvalue of its Hessian with respect to the readouts (if the Hessian is zero, the risk is constant). Gradient flow from \eqref{eq:refine_init} exists for every $\tau\ge0$, the readouts converge to a minimizer, and
\begin{equation}\label{eq:refinement_flow}
\RR_{t,L}(\tau)-\RR_{t,L}^\star\le e^{-2\delta\lambda_+\tau}\bigl(\RR_{t,L}(0)-\RR_{t,L}^\star\bigr).
\end{equation}
\item \emph{Depth helps.} For this fixed history, let $\RR_{t,\ell}^\star$ be the optimal risk of round $t$ when it has $\ell\ge1$ readouts. Then $\RR_t^{\rm ad}\le\RR_{t,\ell+1}^\star\le\RR_{t,\ell}^\star\le\RR_{t,1}^\star\le\RR_{t-1,L}$ for every $\ell$, and $\RR_{t,1}^\star<\RR_{t-1,L}$ unless $\widetilde c_t=0$ almost surely. If the effects $E_1,\ldots,E_t$ span the probe predictions $p(s_1),\ldots,p(s_t)$ almost surely, then $\RR_{t,\ell}^\star\to\RR_t^{\rm ad}$ as $\ell\to\infty$.
\item \emph{Adaptation to each task.} Suppose that, almost surely, the effects $E_1,\ldots,E_t$ span the probe predictions and the positive eigenvalues of $\widetilde A_t$ lie in $[a',b']$, $0<a'<b'$, and set $\kappa'=b'/a'$. Then
\begin{equation}\label{eq:heterorate}
\RR_{t,L}^\star-\RR_t^{\rm ad}\le4\Bigl(\frac{\sqrt{\kappa'}-1}{\sqrt{\kappa'}+1}\Bigr)^{2L}\bigl(\RR_{t-1,L}-\RR_t^{\rm ad}\bigr).
\end{equation}
If these conditions hold in every round $t\le T$ with the same $[a',b']$, the readouts of every round are at their optimum, the positive eigenvalues of $\Sig\Gamma$ lie in $[a,b]$ as in \cref{thm:training}, with the same $\rho$, and $L\ge\frac14\sqrt{\kappa'}\log(8/\rho^2)$, then $\RR_{t,L}\le8\rho^{2t}\RR_0$ for every $t\le T$.
\end{enumerate}
\end{theorem}
Part~1 needs no condition on the Hessian, which is singular in the experiments of \cref{sec:experiments}. Parts~1 and~2 hold for any earlier rounds, so the layers can also be applied once, after a loop without them. At its optimum, the loop of \cref{thm:training} executes the best rule shared by all tasks, with risk $\RR_t^\star\ge\RR_t^{\rm ad}$. Part~3 says that the added layers follow the best harness of each task instead, in expected loss: in every round they remove all but a fraction, exponentially small in $L$, of the expected gap between the starting harness $\theta_{t-1,L}$ and the benchmark, without further evaluations. The readouts are shared by all tasks, so the loss of a single task can increase in a round; the exact step along the correction (\cref{rem:refinescope}) prevents this. The benchmark $\Had_t$ is the conjugate-residual iterate and satisfies $\RR_t^{\rm ad}\le4\rho^{2t}\RR_0$ by \cref{thm:training}. With the stated depth the factor in \eqref{eq:heterorate} is at most $\rho^2/2$, so the loop keeps the accelerated rate.

Whether it needs fewer evaluations than the loop of \cref{thm:training} depends on the tasks. By \eqref{eq:heterorate}, the optimal refined risk of round $t$ is below the best shared risk $\RR_t^\star$ whenever the right side of \eqref{eq:heterorate} is smaller than $\RR_t^\star-\RR_t^{\rm ad}$, the part of the risk that only task adaptation removes. If tasks differ only in the scale of the executor's response, one added layer solves every task after the first evaluation, whereas the loop of \cref{thm:training} needs as many evaluations as there are scales (\cref{rem:scale_refine}). If the shared rule already attains the benchmark, this part is zero, and the refined loop can be the slower one even at the stated depth (\cref{rem:refine_slower}). The bounds hold for any parameters of the layers of \cref{fig:proposer}: they supply one new direction per round and enter only through the span condition and $\kappa'$, which is small when the observed effects are nearly orthogonal and, as \cref{sec:exprefinement} shows, can be large when the refinement is shallow; $b'=T$ is always admissible. Normalizing each update bounds the spectrum of $\widetilde A_t$ for every task, so part~2 needs no spectral assumption. The proof is in \cref{app:refinementproof}.

\subsection{Correcting an executor under covariate shift}\label{sec:shift}
The executor is pretrained on one input distribution and then frozen. For large $N$ its preconditioner in \eqref{eq:executor} is close to $\Sigma_{\mathrm{pre}}^{-1}$, so that $\Sig\Gamma$ is close to the identity when a task's inputs follow the pretraining distribution and its evaluation set is large, and its eigenvalues move away from one under covariate shift. In-context learning from the task's own examples is then biased in general, however many examples there are \citep{zhang2024}. These eigenvalues are the ones that govern \cref{thm:training}, and the next result says that optimizing the harness removes the bias.
\begin{corollary}[Correction under covariate shift]\label[corollary]{thm:shift}
Let the positive eigenvalues of $\Sig\Gamma$ lie in $[a,b]$, $0<a<b$, for almost every task, with $\kappa$ and $\rho$ as in \cref{thm:training}. In parts~1 and~2 the labels are noiseless, $y=X\wo$.
\begin{enumerate}
\item \emph{Without optimization.} The task's evaluation examples, used as demonstrations and each repeated $N/n$ times when $N$ is a multiple of $n$, form a harness with moment $s_1$. With $(\lambda_i,u_i)$ the positive eigenpairs of $X\Gamma X^\top/n$, whose eigenvalues are the positive eigenvalues of $\Sig\Gamma$, and $u_i$ orthonormal, its loss is $\Fo(s_1)=\frac1{2n}\sum_i(1-\lambda_i)^2\ip{u_i}{y}^2\ge\min_{\lambda\in[a,b]}(1-\lambda)^2\,\Fo(0)$. This loss exceeds that of the empty harness when $a>2$ and $\Fo(0)>0$. For a fixed evaluation set, it vanishes for every task vector if and only if all positive eigenvalues of $\Sig\Gamma$ equal one.
\item \emph{With optimization.} Every task has a harness with zero evaluation loss, and the loop of \cref{thm:training}, with every round at its optimum, satisfies $\RR_t^{\rm ICH}\le4\rho^{2t}\RR_0$. If the evaluation queries span $\R^d$, a harness has zero evaluation loss only if its induced predictor is $\Gamma\theta=\wo$.
\item \emph{Limit.} For arbitrary labels, every harness has loss $\widehat L_\omega(\theta)\ge C_\omega$, the loss of the best linear predictor on the evaluation set.
\end{enumerate}
\end{corollary}
Part~1 is the cost of leaving the harness alone. Unless the executor matches the task, the task's own examples are a biased context, and more of them do not in general remove this bias: for a fixed executor their induced predictor is $\Gamma\widehat\Sigma\wo$ (\cref{sec:architecture}), and with more examples $\widehat\Sigma$ approaches the covariance of the task's inputs, not $\Gamma^{-1}$; under a strong shift they are worse than an empty context. Part~2 says that this bias is not a limit of the frozen executor. The map $\theta\mapsto\Gamma\theta$ from harnesses to predictors is onto, so a correcting harness exists under any shift, and the trained proposer finds it without access to $\Gamma$: the shift is paid in evaluations, $O(\sqrt\kappa\log(1/\varepsilon))$, and not in accuracy. Under the conditions of \cref{thm:refinement}, the added layers keep this rate while following the task-adaptive benchmark in expected loss; whether they lower the number of evaluations depends on the tasks.

Part~3 marks what harness optimization cannot do. It moves the executor within its class of linear predictors, so the part of the labels that no linear predictor fits on the evaluation set, from noise or a nonlinear target, leaves the floor $C_\omega$. A second limit concerns new queries: for $n<d$ the evaluation loss can vanish while the components of the task outside the span of the evaluation queries remain undetermined (\cref{app:heldoutproof}). The shift considered here is between the pretraining of the executor and the tasks on which the proposer is trained and run; a proposer trained on one task family and run on another is not covered. The proof is in \cref{app:shiftproof}.

\section{Experimental Validation}\label{sec:experiments}
We test the results of \cref{sec:results} in the linear-regression model of \cref{sec:model}. The executor is a linear-attention layer set to the trained solution of \citet{zhang2024}; its preconditioner $\Gamma$ has condition number about $4$, and no proposer receives $\Gamma$. A harness is an explicit set of $N$ demonstrations, and one evaluation runs the attention forward pass on a fixed evaluation set and returns queries, predictions, and labels. Tasks have random rotations, $\wo\sim\mathcal N(0,I_d/d)$, and a prescribed spectrum of $\Sig\Gamma$, and $n=d$; in the small problem of \cref{sec:exptraining} the input covariance is instead drawn without reference to $\Gamma$, and $n<d$. We report the relative gap $\Fo(\theta)/\Fo(0)$ after each evaluation. Two reference proposers appear throughout: Chebyshev iteration, which is told the spectral interval of $\Sig\Gamma$, and the \emph{adaptive} proposer, a per-task least-squares fit over the evaluated span, which attains the task-adaptive benchmark \eqref{eq:adaptive_benchmark}; it has a trace-only form (\cref{app:trace_details}), and we compute it with $\Gamma$ as a reference.

\begin{figure}[!t]
\centering\includegraphics[width=0.85\textwidth]{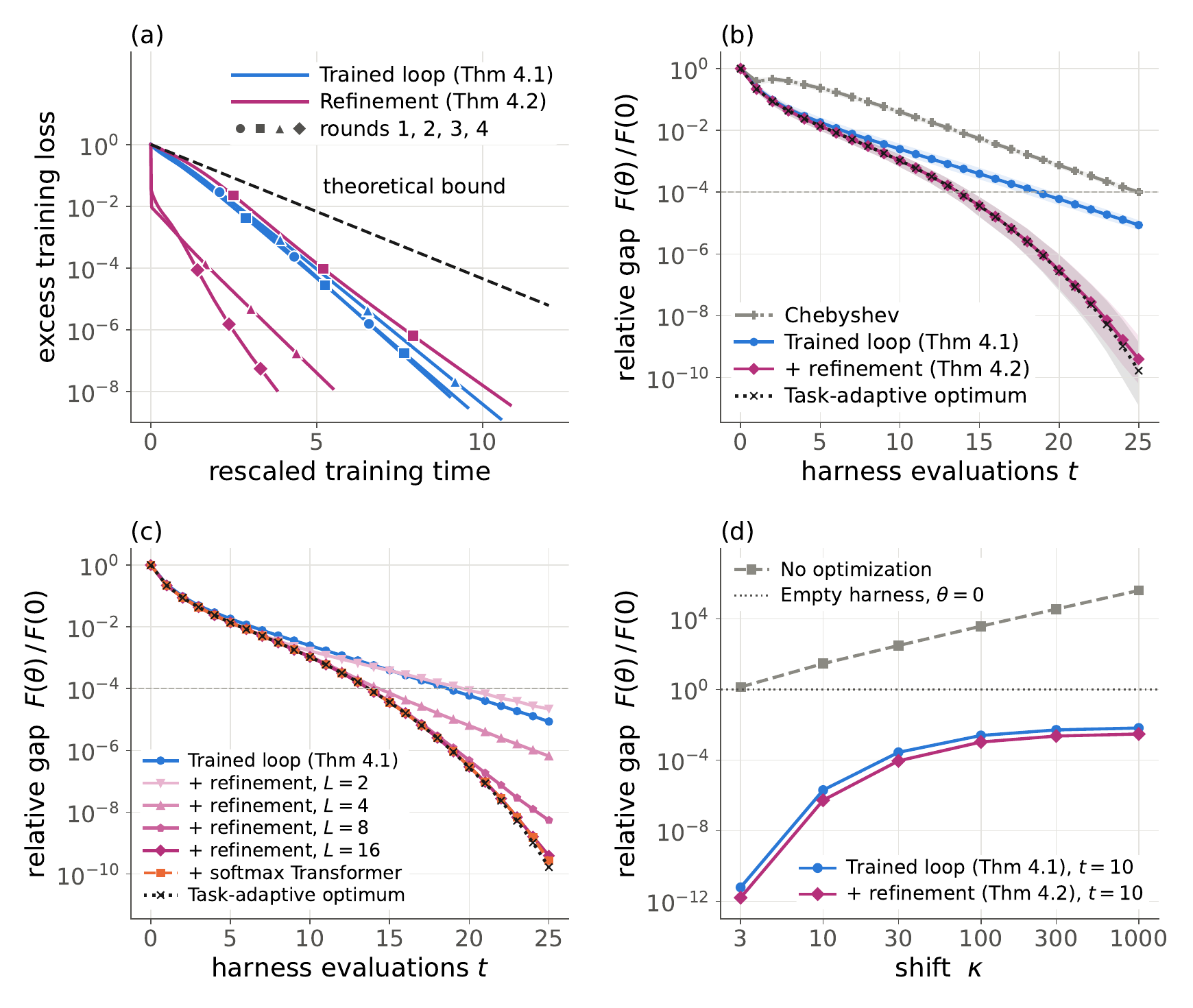}
\caption{Training, acceleration, depth, and shift. \textbf{(a)} Excess training loss relative to its initial value under full-batch gradient descent with small steps, one curve per round, with a marker for each round. Time is rescaled by the rate in \eqref{eq:round_flowrate} or \eqref{eq:refinement_flow}, with the smallest positive eigenvalue of the Hessian, so both bounds are the dashed line. \Cref{thm:training}: rounds 1--3 of the layer in \cref{fig:proposer} at $d=5$, $n=3$. \Cref{thm:refinement}: the matrix readouts of rounds 2--4 at $d=32$, with one refinement layer in every round; the Hessian is singular in rounds 2 and 3. \textbf{(b)} Median relative gap and interquartile range on $1000$ new tasks ($d=32$, eigenvalues of $\Sig\Gamma$ in $[1,100]$), with $L=16$ refinement layers per round and the step sizes of \cref{rem:refinescope}. Chebyshev iteration is told the spectral interval; the task-adaptive optimum is a lower bound for every loop. \textbf{(c)} Same tasks, medians, with $L$ refinement layers per round or a four-layer softmax Transformer in their place, which outputs a correction to the gradient direction (\cref{sec:exprefinement}). \textbf{(d)} Correction under shift (\cref{thm:shift}): the family of (b) with the eigenvalues of $\Sig\Gamma$ in $[1,\kappa]$, and one loop trained for each $\kappa$. Medians over $1000$ new tasks of the loss relative to the empty harness (dotted line): for the harness without optimization, whose demonstrations are the task's own evaluation examples, and after $10$ evaluations for the trained loop and for the loop with $L=16$ refinement layers. The proposers in (b)--(d) are trained with Adam; only (a) uses the gradient dynamics of the theorems. The dashed line in (b) and (c) marks $10^{-4}$.}\label{fig:refinement}
\end{figure}

\Cref{fig:refinement} collects the tests, one panel per claim: (a) the training statements of \cref{thm:training,thm:refinement}, (b) their rates, (c) the role of depth, and (d) the correction under shift of \cref{thm:shift}. These are controlled tests of the specified model, not language-model benchmarks. \Cref{app:experiments} gives the protocols and an experiment with keys that read the feedback.

\subsection{Training the loop}\label{sec:exptraining}
We train the query and key weights of the layer in \cref{fig:proposer} by full-batch gradient descent with small steps, which discretizes the gradient flow of \cref{thm:training}, for the three rounds of a small problem, $d=5$ and $n=3$, on $8000$ tasks whose inputs have task-specific spectra, log-uniform in $[0.3,3]$. The earlier rounds are frozen after training with Adam, within a relative $10^{-5}$ of their optimal risks. Each round starts from five initializations with $\delta=1$ in \eqref{eq:unbalanced_round}, four random ones with $m=4$ and one with $m=1$. All fifteen runs stay below the bound \eqref{eq:round_flowrate} at every step (\cref{fig:refinement}a shows one per round), with $\lambda_+=1.14$, $0.342$, and $0.115$ in rounds one to three. The readouts of \cref{thm:refinement} train in the same way inside the loop: with one refinement layer in every round at $d=32$, the matrix readouts of rounds two to four stay below the bound \eqref{eq:refinement_flow}, with $\lambda_+=16.05$, $0.0340$, and $0.00341$, although the Hessian is singular in rounds two and three. When the earlier rounds have sixteen layers, the smallest positive eigenvalue of the same readout is below $10^{-8}$ in rounds three and four, so that the rate guaranteed by \eqref{eq:refinement_flow} is too slow to observe; the remaining experiments therefore train the layer of \cref{fig:proposer} and the readouts with Adam (\cref{app:refinement}).

\subsection{Acceleration, depth, and shift}\label{sec:exprefinement}
We run the loop on a \emph{random-spectrum family}, in which each task has its own spectrum: the eigenvalues of $\Sig\Gamma$ are $1$, $\kmis=100$, and log-uniform draws between them, at $d=n=32$. Without further layers, the loop is the one of \cref{thm:training}. We add $L$ layers to every round, with scalar readouts $C_{\ell}=\alpha_{\ell}I_t$ shared by all tasks, and with the two exact step sizes of \cref{rem:refinescope}, on the proposed update and on the correction of the added layers, each a ratio of trace inner products that minimizes the task's loss. The layer of \cref{fig:proposer} and the readouts are trained with Adam on $8000$ tasks, one round after another, to within a relative $10^{-4}$ of the least-squares risk in every round, and the loops run on $1000$ new tasks; the added layers use no evaluations. With added layers, the gap reported after $t$ evaluations is that of $\theta_{t,L}$, the harness handed over in round $t$, measured by an execution that the loop does not use.

\paragraph{Rates.}
Without added layers, the median gap first falls below $10^{-4}$ after $19$ evaluations, ahead of Chebyshev iteration, which is told the spectral interval (\cref{fig:refinement}b); the learned rule is the same for every task. With $L=16$ the gap falls below $10^{-4}$ after $14$ evaluations, as for the task-adaptive optimum, and the median coincides with the optimum until the last few rounds, consistent with part~3 of \cref{thm:refinement}.

\paragraph{Depth.}
With $L=1,2,4,8,16$ the median gap falls below $10^{-4}$ after $19$, $20$, $15$, $14$, and $14$ evaluations (\cref{fig:refinement}c). Shallow refinement can be worse than none: with $L=2$ the late rounds lose to the loop without added layers. Parts~2 and~3 of \cref{thm:refinement} do not exclude this, because they compare each round with its starting harness $\theta_{t-1,L}$, not with another loop (\cref{rem:refine_slower}). Part~3 depends on the loop through $\kappa'$, which must be measured in the loop that is run. A shallow refinement leaves the observed effects correlated: at $t=15$ the median $\kappa'$ is about $2.4\times10^8$ with $L=2$ and $12$ with $L=16$. At these medians the depth condition of part~3 fails by orders of magnitude for $L=2$ and holds for $L=16$; the bound itself requires an interval common to all tasks, which medians do not verify.

\paragraph{Softmax attention.}
A softmax Transformer with $2$, $4$, or $8$ layers in place of the added layers also reaches $10^{-4}$ after $14$ evaluations, and no task diverges (\cref{fig:refinement}c shows four layers). This lies outside our theory, and the comparison favors the Transformer: rather than predicting updates directly, it outputs a correction to the gradient direction $\widetilde c_t$, warm-started across rounds, and it is trained on $50{,}000$ tasks rather than $8000$, with a per-task normalized loss. As for the refinement layers, its step sizes come from the traces and a linear layer proposes each update. When a four-layer softmax Transformer instead replaces the whole proposer and predicts the update directly, it ends above the empty harness on about $7\%$ of the test tasks. With a step size computed from the traces, at no further evaluation, it is stable and reaches $10^{-4}$ after $17$ evaluations, against $19$ for the trained loop, but its rate stays linear (\cref{app:refinement}).

\paragraph{Shift.}
In \cref{fig:refinement}d the eigenvalues of $\Sig\Gamma$ lie in $[1,\kappa]$, drawn as above, and a loop is trained for each $\kappa$, for up to $60$ rounds. Without optimization, the task's own examples give a median loss $1.4$ times that of the empty harness at $\kappa=3$, $3.8\times10^3$ times at $\kappa=100$, and $4.0\times10^5$ times at $\kappa=1000$. The trained loop removes this bias at every $\kappa$, and the shift is paid in evaluations, as \cref{thm:shift} states: the median gap falls below $10^{-4}$ after $4$, $7$, $12$, $19$, $29$, and $43$ evaluations at $\kappa=3,10,30,100,300,1000$, against $4$, $8$, $14$, $26$, $44$, and $80$ for Chebyshev iteration. With $L=16$ added layers the counts are $4$, $7$, $10$, $14$, $17$, and $20$, within one evaluation of the task-adaptive optimum.

\paragraph{Transfer.}
Every trained weight acts on quantities of size $t$, so a loop trained at $d=64$ runs unchanged at $d=128$ with a new executor, where its evaluation counts change by at most one (\cref{fig:transfer} in \cref{app:refinement}, which also gives the protocols).

\section{Conclusion}\label{sec:conclusion}
We studied whether a Transformer can learn to optimize the ICH of a frozen executor from execution traces alone. In a linear-regression model the answer is positive: a one-layer linear-attention proposer, trained in a closed loop one round at a time, learns an accelerated update rule from recorded traces; trained layers added to every round adapt this rule to each task without further evaluations; and the resulting loop corrects the bias of the frozen executor under covariate shift, at a cost in evaluations only. These results have clear limits. The harness is a set of real-valued demonstrations that a one-step linear-attention executor reads only through their moment, so discrete instructions, tools, and nonlinear executors are outside the model. The rounds are trained one after another by full-batch gradient flow, not jointly or by stochastic gradients; the adaptation to each task requires enough trained depth per round and a spectral condition on the observed effects, and whether a single layer that reads the feedback is accelerated remains open. Finally, all guarantees concern the evaluation loss on the evaluation queries: the evaluation set does not determine the components of a task outside their span, and \cref{app:heldoutproof} quantifies the resulting error on new queries.

\section*{Acknowledgments}
WH was supported by JST BOOST ({JPMJBY24G6}). TS and MB were partially supported by JSPS KAKENHI (24K02905) and JST ERATO (JPMJER2601).
This research is supported by the National Research Foundation, Singapore, Infocomm Media Development Authority under its Trust Tech Funding Initiative, and the Ministry of Digital Development and Information under the AI Visiting Professorship Programme (award number AIVP-2024-004). Any opinions, findings and conclusions or recommendations expressed in this material are those of the author(s) and do not reflect the views of National Research Foundation, Singapore, Infocomm Media Development Authority, and the Ministry of Digital Development and Information.
\FloatBarrier
\bibliographystyle{plainnat}
\bibliography{references}
\clearpage
\appendix
\crefalias{section}{appendix}
\crefalias{subsection}{appendix}
\numberwithin{equation}{section}
\startcontents[appendix]
\section*{Contents of the Appendix}
\printcontents[appendix]{}{1}{\setcounter{tocdepth}{2}}
\clearpage
\section{Proofs and Details for Learning from Finite Traces}\label{app:learning}\label{app:meta}
This appendix supplies the trace identities of the closed loop, all proofs for \cref{sec:training}, keys that also read the feedback, the training of position-only keys on fixed probes, and the spectral and statistical statements used there. Identification of the full executor is not an assumption of these learning results. Throughout the appendices, $v(\theta):=\Gamma\theta$ denotes the predictor induced by the harness $\theta$, and $\wb:=X^\top y/n$ the label moment.

\subsection{Trace identities, attention, and the span benchmark}\label{app:trace_details}
The evaluation kernel $K=X\Gamma X^\top/n$ is positive semidefinite, with $\range K=\range X$ and $\rank K=\rank X$. Its positive eigenvalues are the nonzero eigenvalues of $\Sig\Gamma$. The kernel is an analysis object, not an input supplied to the proposer. The projection $y_\parallel$ in \cref{sec:model} can equivalently be written $KK^+y$.

\paragraph{Finite-trace identities.}
For the probes \eqref{eq:probe}, $s_j=(\Sig\Gamma)^{j-1}\wb$ and $p(s_j)=K^jy$. With the constant $C_\omega$ removed, the loss of a combination is
\[
\Fo(S_t\beta)=\Fo(0)+\beta^\top c_t+\tfrac12\beta^\top A_t\beta.
\]
The task-adaptive benchmark has the trace-only representation
\[
\beta_t^{\rm ad}=-A_t^+c_t,\qquad \Had_t=S_t\beta_t^{\rm ad}.
\]
Although the coefficient vector may be nonunique, the minimizing harness within $\Span S_t$ is unique.

\begin{proof}[Verification of the trace identities and benchmark]
Positive definiteness of $\Gamma$ gives $\ker(X\Gamma X^\top)=\ker X^\top$, hence $\range K=\range X$. Writing $J=X\Gamma^{1/2}/\sqrt n$, the positive eigenvalues of $K=JJ^\top$ are those of $J^\top J=\Gamma^{1/2}\Sig\Gamma^{1/2}$, which is similar to $\Sig\Gamma$. The first probe satisfies $p(s_1)=Ky$. Applying $X\Gamma$ to the recurrence \eqref{eq:probe} gives $p(s_{j+1})=Kp(s_j)$ and proves the power identity by induction. Linearity gives $p(S_t\beta)=\sum_j\beta_jp(s_j)$; expanding the squared loss gives the stated quadratic, which is \eqref{eq:reduced_trace}.

The normal equation $A_t\beta=-c_t$ is consistent: if $A_t\beta=0$, then $\sum_j\beta_jp(s_j)=0$, hence $\beta^\top c_t=0$, so $c_t\in\range A_t$. Its minimum-norm coefficient solution is $-A_t^+c_t$. Every probe lies in $\range X^\top$, and $X\Gamma$ is injective on this subspace: if $z=X^\top a$ and $X\Gamma z=0$, then $z^\top\Gamma z=a^\top X\Gamma z=0$, so $z=0$. Least squares has unique fitted predictions, and thus a unique minimizing harness on this subspace. No inversion of $\Sig$ is used.
\end{proof}

\paragraph{Closed-loop identities.}
For the loop of \cref{sec:architecture}, $g_j=\wb-\Sig\Gamma\theta_j$ and $p(g_j)=Ky^{(j)}$. By induction, $\theta_j\in\Span S_j$, $g_j\in\Span S_{j+1}$, and $\Delta_i\in\Span S_i$. Hence every executed harness lies in $\range X^\top$, and $\Fo(\theta_t)\ge\Fo(\Had_t)$. The part of $y^{(j)}$ orthogonal to $\range X$ is $y-y_\parallel$ for every $j$, so $\Fo(\theta_j)=\frac1{2n}\norm{y^{(j)}_\parallel}^2$ with $y^{(j)}_\parallel=y_\parallel-p(\theta_j)\in\range K$.

\paragraph{Attention realization.}
Token $i<t$ stores the past update $\Delta_i$ and the one-hot position $\pi_i$, and token $t$ stores the residual moment $g_{t-1}$ and $\pi_t$. The proposal head has query $W_{Q,t}$, keys $W_{K,t}e_i^{(t)}$, and the fixed matrix $W^{PV}$, which passes on the stored direction; here $e_i^{(t)}=\pi_i$ for the keys of \cref{sec:architecture}, and $e_i^{(t)}\in\R^{2t}$ for the feedback-reading keys defined below. The query token stores $\theta_{t-1}$ and a constant $1$, and the residual connection adds the attention output to it. Token by token, \eqref{eq:network} reads
\begin{equation}\label{eq:factor}
\theta_t=\theta_{t-1}+\ip{W_{Q,t}}{W_{K,t}e_t^{(t)}}\,g_{t-1}+\sum_{i<t}\ip{W_{Q,t}}{W_{K,t}e_i^{(t)}}\,\Delta_i .
\end{equation}
At the demonstration level, when $N=n$ and the inputs are the evaluation queries, $g_{t-1}$ is the demonstration set whose labels are the current errors $y^{(t-1)}$, and every executed harness is a combination of such label vectors. For other $N$, the same moment is realized as in \cref{sec:model}.

\paragraph{Keys that also read the feedback.}\label{app:feedbackkeys}
The proofs of this appendix cover a proposer whose keys read, besides the position codes, the feedback on the past updates. We call such keys \emph{feedback-reading} and those of \cref{sec:architecture} \emph{position-only}. The features of token $i<t$ are then $e_i^{(t)}\in\R^{2t}$: the code $\pi_i$, the $t-1$ inner products $\ip{E_i}{E_j}$, $j<t$, of its observed effect with those of the past updates, and the inner product $-\ip{E_i}{y^{(t-1)}}$ with the current residual labels. The inner products are divided by $\norm{y^{(t-1)}}^2+\sum_{j<t}\norm{E_j}^2$, which keeps every entry in $[-1,1]$; if this sum is zero, they are set to zero. The new token has $e_t^{(t)}=(\pi_t,0,0)$, because its effect has not been observed, and the key matrix is $W_{K,t}\in\R^{m\times2t}$. In matrix form, write
\begin{equation}\label{eq:feedback_stats}
\bar A_t=\Bigl[\tfrac1n\ip{E_i}{E_j}\Bigr]_{i,j<t}\in\R^{(t-1)\times(t-1)},\qquad
\bar c_t=-\Bigl[\tfrac1n\ip{E_i}{y^{(t-1)}}\Bigr]_{i<t}\in\R^{t-1},\qquad
r_t=\tr(\bar A_t)+\tfrac1n\norm{y^{(t-1)}}^2 .
\end{equation}
The factors $1/n$ cancel in the features: token $i<t$ carries the $i$-th row of $\bar A_t/r_t$ and the entry $\bar c_{t,i}/r_t$. The vector $\bar c_t$ and the matrix $\bar A_t$ are the gradient and the curvature of $\Fo$ at $\theta_{t-1}$ along the past updates, and the feedback gain \eqref{eq:adaptation_gain} of \cref{thm:gain} equals $\mathcal G_t=\frac12\E_\omega[\norm{\bar c_t}^2/r_t]$.
The proofs use the trained product $z_t=W_{K,t}^\top W_{Q,t}\in\R^{2t}$, in which the scores of \eqref{eq:factor} are linear. Up to the order of its entries, write $z_t=(\eta_t,\alpha_t,u_t,v_t)\in\R\times\R^{t-1}\times\R^{t-1}\times\R$, where $\eta_t$ multiplies the position code of the new token, $\alpha_t$ the position codes of the past updates, $u_t$ the rows of $\bar A_t/r_t$, and $v_t$ the entries of $\bar c_t/r_t$; for $t=1$ only $\eta_1$ enters, since there are no past updates. With $w_t=(w_{t,i})_{i<t}$, the scores in \eqref{eq:factor} on the past updates are
\begin{equation}\label{eq:scores}
w_t=\alpha_t+\frac{\bar A_tu_t}{r_t}+v_t\,\frac{\bar c_t}{r_t}\in\R^{t-1}.
\end{equation}
Position-only keys are the case $u_t=0$, $v_t=0$, in which $z_t=(\eta_t,\alpha_t)\in\R^t$.

\paragraph{Key features and their normalization.}
The features $e_i^{(t)}$ are computed from the recorded traces by a fixed front end. The entries of $\bar A_t$ and $\bar c_t$ are inner products of the trace vectors $E_i$ and $y^{(t-1)}$, which fixed linear-attention heads produce, as in the proof of \cref{thm:refinement}. Adding the diagonal of $\bar A_t$ to $\norm{y^{(t-1)}}^2/n$ gives $r_t$, and one division normalizes the channels. The division is an explicit normalization step, of the kind a normalization layer performs; it is not computed by linear attention and is not trained. If $r_t=0$, then $y^{(t-1)}=0$ and every $E_i$ vanishes, and the features are set to zero. Since $\bar A_t$ is positive semidefinite, the Cauchy--Schwarz and arithmetic--geometric mean inequalities give
\begin{equation}\label{eq:feature_bounds}
\bar A_t\preceq\tr(\bar A_t)I_{t-1}\preceq r_tI_{t-1},\qquad
\norm{\bar c_t}\le\bigl(\tr(\bar A_t)\norm{y^{(t-1)}}^2/n\bigr)^{1/2}\le\tfrac12r_t .
\end{equation}
The loss along the past updates has the same form as along the probes: for $w\in\R^{t-1}$,
\begin{equation}\label{eq:past_quadratic}
\Fo\Bigl(\theta_{t-1}+\sum_{i<t}w_i\Delta_i\Bigr)=\Fo(\theta_{t-1})+w^\top\bar c_t+\tfrac12w^\top\bar A_tw .
\end{equation}

\subsection{Proof of the training theorem}\label{app:trainingproof}
\begin{proof}[Proof of \cref{thm:training}, part~1]
We prove the statement for any fixed averaging distribution, including the uniform measure on $\mathcal D_M$, and suppress hats. The proof is written for feedback-reading keys; for the position-only keys of \cref{thm:training}, $z_t$ keeps its entries $(\eta_t,\alpha_t)\in\R^t$ and $\Phi_t$ its first $t$ columns, and nothing else changes. By \eqref{eq:recursion} and \eqref{eq:scores}, the residual labels and the loss of round $t$ satisfy
\begin{equation}\label{eq:round_loss}
y^{(t)}=y^{(t-1)}-\Phi_tz_t,\qquad
\Fo(\theta_t)=\Fo(\theta_{t-1})-\frac1n\ip{\Phi_tz_t}{y^{(t-1)}}+\frac1{2n}\norm{\Phi_tz_t}^2 ,
\end{equation}
where $\Phi_t\in\R^{n\times 2t}$ depends on the task and on the rounds before $t$, but not on $z_t$. Its columns are $Ky^{(t-1)}=p(g_{t-1})$, the vectors $E_i$, the vectors $\sum_iE_i(\bar A_t)_{ij}/r_t$, and the vector $\sum_iE_i\bar c_{t,i}/r_t$. They lie in $\range X$, which gives the second identity by \eqref{eq:loss_raw}. By \eqref{eq:feature_bounds} the last two kinds of columns have norm at most $(\sum_i\norm{E_i}^2)^{1/2}$, and $\norm{E_i}\le\norm{y^{(i-1)}}+\norm{y^{(i)}}$, so by induction $\norm{y^{(j)}}\le C_j(1+\norm K_{\rm op})^j\norm y$ with constants $C_j$ that depend only on the frozen parameters. Since $\norm K_{\rm op}=\lambda_{\max}(\Sig\Gamma)$, the moment assumption of \cref{sec:trainingproc} makes the moments below finite, and taking expectations in \eqref{eq:round_loss} gives
\begin{equation}\label{eq:round_quadratic}
\RR_t^{\rm ICH}=\RR_{t-1}^{\rm ICH}-(h_t^{\rm ICH})^\top z_t+\tfrac12z_t^\top H_t^{\rm ICH}z_t,\qquad
H_t^{\rm ICH}=\tfrac1n\E_\omega\bigl[\Phi_t^\top\Phi_t\bigr],\qquad h_t^{\rm ICH}=\tfrac1n\E_\omega\bigl[\Phi_t^\top y^{(t-1)}\bigr].
\end{equation}
Thus $H_t^{\rm ICH}$ is the Hessian in \cref{thm:training}. The quadratic is convex because $H_t^{\rm ICH}\succeq0$ and bounded below because $\Fo\ge0$, so it attains its minimum and $h_t^{\rm ICH}\in\range H_t^{\rm ICH}$. The minimizers are the solutions of $H_t^{\rm ICH}z_t=h_t^{\rm ICH}$, and the minimum is the least-squares value
\begin{equation}\label{eq:round_min}
\RR_t^{\rm ICH,\star}=\RR_{t-1}^{\rm ICH}-\tfrac12(h_t^{\rm ICH})^\top\bigl(H_t^{\rm ICH}\bigr)^{+}h_t^{\rm ICH}.
\end{equation}
Both moments are averages over recorded traces, so the minimum and $\lambda_+$ can be computed without access to $\Gamma$. If $H_t^{\rm ICH}=0$ the risk is constant and there is nothing to prove.

Write $\chi=W_{Q,t}\in\R^m$ for the query vector and let $\nabla_t\in\R^{2t}$ be the gradient of $\RR_t^{\rm ICH}$ with respect to $z_t=W_{K,t}^\top\chi$. The factor flows are
\[
\dot\chi=-W_{K,t}\nabla_t,\qquad\dot W_{K,t}=-\chi\nabla_t^\top ,
\]
so $\frac{d}{d\tau}\norm{\chi}^2=\frac{d}{d\tau}\norm{W_{K,t}}_F^2=-2\chi^\top W_{K,t}\nabla_t$. Hence $\norm{\chi}^2-\norm{W_{K,t}}_F^2$ is conserved, and \eqref{eq:unbalanced_round} gives $\norm{\chi(\tau)}^2\ge\delta$ for all $\tau$. The scores move as $\frac{d}{d\tau}(W_{K,t}^\top\chi)=-\norm{\chi}^2\nabla_t-W_{K,t}^\top W_{K,t}\nabla_t$, so
\begin{equation}\label{eq:round_descent}
\frac{d\RR_t^{\rm ICH}}{d\tau}=-\norm{\chi}^2\norm{\nabla_t}^2-\norm{W_{K,t}\nabla_t}^2\le-\delta\norm{\nabla_t}^2 .
\end{equation}
Let $z_t^\star$ be a minimizer. The gradient equals $H_t^{\rm ICH}(z_t-z_t^\star)$, and $\RR_t^{\rm ICH}-\RR_t^{\rm ICH,\star}=\frac12(z_t-z_t^\star)^\top H_t^{\rm ICH}(z_t-z_t^\star)$. A positive semidefinite matrix $H$ whose positive eigenvalues are at least $\lambda_+$ satisfies $\norm{Hx}^2\ge\lambda_+x^\top Hx$ for every $x$, so
\begin{equation}\label{eq:round_pl}
\norm{\nabla_t}^2\ge2\lambda_+\bigl(\RR_t^{\rm ICH}-\RR_t^{\rm ICH,\star}\bigr)
\end{equation}
without a rank condition, and Gr\"onwall's inequality gives \eqref{eq:round_flowrate}. Write $\mathcal E=\RR_t^{\rm ICH}-\RR_t^{\rm ICH,\star}$. The squared norm of the parameter velocity equals $-d\mathcal E/d\tau$, so by \eqref{eq:round_descent} and \eqref{eq:round_pl} this norm is at most $-\sqrt{2/(\delta\lambda_+)}\,\frac{d}{d\tau}\sqrt{\mathcal E}$. The trajectory therefore has length at most $\sqrt{2\mathcal E(0)/(\delta\lambda_+)}$, which excludes finite-time blow-up and shows that the parameters converge. Substituting the empirical distribution proves the finite-task statement without a sampling assumption.
\end{proof}
An initialization satisfying \eqref{eq:unbalanced_round} is obtained by drawing $W_{K,t}(0)$ with independent $\mathcal N(0,\sigma^2)$ entries and choosing any query vector with $\norm{W_{Q,t}(0)}^2=\norm{W_{K,t}(0)}_F^2+\delta$. Minimizers of a round need not be unique, but they propose the same harness. If $z_t$ and $z_t'$ both minimize, then $(z_t-z_t')^\top H_t^{\rm ICH}(z_t-z_t')=0$, so $\Phi_t(z_t-z_t')=0$ for almost every task. The two proposals then have the same prediction vector, and they coincide because $X\Gamma$ is injective on $\range X^\top$.

\paragraph{Training position-only keys on fixed probes.}\label{app:positional}
By \cref{thm:shared}, a loop with position-only keys executes the harnesses $S_t\beta_t^\star$. The coefficients $\beta_t^\star$ can also be trained directly, all rounds at once, by executing the probes \eqref{eq:probe} themselves, whose traces do not depend on any parameter. A head with \emph{position-only keys} has query $W_Q\pi_t$ and keys $W_K\pi_j$ with square matrices $W_Q,W_K\in\R^{T\times T}$, which the proof below uses, and it forms the combination $S_tb_t$ with $b_t=(B_{t,1:t})^\top$ and $B=W_Q^\top W_K$. For a training set, let $S_{i,t}$, $A_{i,t}$, and $c_{i,t}$ be the probes and statistics of task $\omega_i$, and define
\begin{equation}\label{eq:empirical_risk}
\widehat\RR_t(\beta)=\frac1M\sum_{i=1}^MF_{\omega_i}(S_{i,t}\beta),\qquad
\widehat H_t=\frac1M\sum_{i=1}^MA_{i,t},\qquad
\widehat h_t=-\frac1M\sum_{i=1}^Mc_{i,t},
\end{equation}
the empirical counterparts of $\RR_t(\beta)$, $H_t$, and $h_t$. The factorized objectives are
\begin{equation}\label{eq:trainrisk}
\RR(\psi)=\sum_{t=1}^{T}\RR_t(b_t),\qquad
\widehat\RR(\psi)=\sum_{t=1}^{T}\widehat\RR_t(b_t),
\end{equation}
with minima $\RR^\star=\sum_t\RR_t^\star$ and $\widehat\RR^\star=\sum_t\widehat\RR_t^\star$, and the initialization satisfies
\begin{equation}\label{eq:unbalanced}
W_Q(0)W_Q(0)^\top-W_K(0)W_K(0)^\top\succeq\delta I_{T},\qquad\delta>0,
\end{equation}
which is obtained by drawing $W_K(0)$ with independent $\mathcal N(0,\sigma^2)$ entries and setting
$W_Q(0)=(W_K(0)W_K(0)^\top+\delta I_{T})^{1/2}O$
for an orthogonal $O$.
\begin{proposition}[Position-only keys on fixed probes]\label[proposition]{prop:positional}
Fix a dataset $\mathcal D_M$ and assume $\widehat H_{T}\succ0$. Full-batch gradient flow on $\widehat\RR$ from \eqref{eq:unbalanced} exists for every $\tau\ge0$ and satisfies
\begin{equation}\label{eq:empirical_flowrate}
\widehat\RR(\psi(\tau))-\widehat\RR^\star
\le e^{-2\delta\lambda_{\min}(\widehat H_{T})\tau}
\bigl(\widehat\RR(\psi(0))-\widehat\RR^\star\bigr).
\end{equation}
For every $t\le T$, the coefficients $b_t(\tau)\in\R^t$ converge, as $\tau\to\infty$, to the unique minimizer $\widehat\beta_t^\star=\widehat H_t^{-1}\widehat h_t$ of $\widehat\RR_t$. For a population distribution with $H_{T}\succ0$, population gradient flow obeys the analogous result
\begin{equation}\label{eq:flowrate}
\RR(\psi(\tau))-\RR^\star
\le e^{-2\delta\lambda_{\min}(H_{T})\tau}
\bigl(\RR(\psi(0))-\RR^\star\bigr),\qquad b_t(\tau)\longrightarrow\beta_t^\star=H_t^{-1}h_t.
\end{equation}
\end{proposition}
\begin{proof}
We prove the statement for any fixed averaging distribution and suppress hats. Let $D\in\R^{T\times T}$ be the gradient with respect to $B$. Its first $t$ entries in row $t$ are the transpose of $H_t(b_t-\beta_t^\star)$, and the remaining entries are zero. The factor flows are
\[
\dot W_Q=-W_KD^\top,\qquad \dot W_K=-W_QD.
\]
Their Gram-matrix difference is invariant:
\begin{equation}\label{eq:invariant}
W_Q(\tau)W_Q(\tau)^\top-W_K(\tau)W_K(\tau)^\top
=W_Q(0)W_Q(0)^\top-W_K(0)W_K(0)^\top\succeq\delta I_{T}.
\end{equation}
Since $W_Q$ is square, $\lambda_{\min}(W_Q^\top W_Q)\ge\delta$. Hence
\begin{equation}\label{eq:descent}
\frac{d\RR}{d\tau}=-\norm{W_KD^\top}_F^2-\norm{W_QD}_F^2\le-\delta\norm D_F^2.
\end{equation}
The objective is quadratic in its active coefficients:
\begin{equation}\label{eq:excess_train}
\RR-\RR^\star=\frac12\sum_{t=1}^{T}(b_t-\beta_t^\star)^\top H_t(b_t-\beta_t^\star).
\end{equation}
Every $H_t$ is a leading principal block of $H_{T}$, so $\norm D_F^2\ge2\lambda_{\min}(H_{T})(\RR-\RR^\star)$, and Gr\"onwall's inequality gives the stated rate. Global existence and convergence of the parameters follow from the path-length argument in the proof of \cref{thm:training}, and positive-definite curvature in every row gives convergence of the coefficients to the unique minimizer.
\end{proof}
The requirement of \cref{prop:positional} is diversity of the pooled responses, not full-rank information within each task: individual $A_{i,T}$ may be singular when $n<d$, even though their average $\widehat H_{T}$ is positive definite. It has the necessary dimension bound
\[
\rank\widehat H_{T}\le\min\left\{T,\sum_{i=1}^M\rank A_{i,T}\right\}\le\min\{T,Mn\}.
\]
The condition $Mn\ge T$ alone is not sufficient. The spectral criterion below provides an equivalent condition for the power-probe basis.

\subsection{Spectral characterization of the optimal shared rule}\label{app:spectral}\label{sec:metarisk}
Let $(\lambda_i,u_i)_{i=1}^r$ be the positive eigenpairs of $K$, and define
\begin{equation}\label{eq:measure}
\mu_\omega=\frac1n\sum_{i=1}^r\ip{u_i}{y}^2\delta_{\lambda_i}.
\end{equation}
Its total mass is $\norm{y_\parallel}^2/n=2\Fo(0)$. In full-rank feature coordinates and for noiseless labels $y=X\wo$, it equals the measure obtained from $G_\omega=\Sig^{1/2}\Gamma\Sig^{1/2}$ and $z_\omega=\Sig^{1/2}\wo$. The prediction-space form also applies when $n<d$.

\begin{lemma}[Loss of a combination of probes]\label[lemma]{lem:looploss}
For every evaluation set and $\beta\in\R^t$,
\[
\Fo(S_t\beta)=\frac12\int\left(1-\sum_{j=1}^t\beta_j\lambda^j\right)^2d\mu_\omega(\lambda).
\]
\end{lemma}
\begin{proof}
By \eqref{eq:probe}, $p(S_t\beta)=\sum_j\beta_jK^jy=\sum_j\beta_jK^jy_\parallel$. Therefore $2n\Fo(S_t\beta)=\norm{(I-\sum_j\beta_jK^j)y_\parallel}^2$. Expand $y_\parallel$ in the positive-eigenvalue eigenvectors of $K$. Null-space label components contribute only to the removed constant.
\end{proof}
For population tasks, let $\mu=\E_\omega\mu_\omega$. For a fixed dataset, let $\widehat\mu_M=M^{-1}\sum_{i=1}^M\mu_{\omega_i}$. The moment conditions in \cref{sec:trainingproc} imply $\int\lambda^{2T}d\mu<\infty$. In this notation,
\begin{equation}\label{eq:metarisk}
\begin{split}
\RR_t(\beta)&=\frac12\int\left(1-\sum_{j=1}^t\beta_j\lambda^j\right)^2d\mu(\lambda)\\
&=\tfrac12\beta^\top H_t\beta-h_t^\top\beta+\RR_0,
\end{split}
\end{equation}
with
\begin{equation}\label{eq:moments}
H_{jl}=\int\lambda^{j+l}d\mu=\E\frac{p(s_j)^\top p(s_l)}n,
\qquad h_j=\int\lambda^jd\mu=\E\frac{p(s_j)^\top y}n.
\end{equation}
The empirical counterparts use $\widehat\mu_M$ and the moments in \eqref{eq:empirical_risk}. Thus both risks are computed from trace products, without differentiating the executor.

\begin{theorem}[Optimal shared rule on finite evaluation sets]\label{thm:meta}
For $1\le t\le T$:
\begin{enumerate}
\item $H_t\succ0$ if and only if the positive support of $\mu$ contains at least $t$ distinct points.
\item In that case $\beta_t^\star=H_t^{-1}h_t$ uniquely minimizes $\RR_t$, and $q_t^\star(\lambda)=1-\sum_{j=1}^t\beta_{t,j}^\star\lambda^j$ uniquely solves
\[
\RR_t^\star=\frac12\min_{\deg q\le t,\ q(0)=1}\int q^2d\mu.
\]
\item If the positive eigenvalues of $K$ lie in $[a,b]$, $0<a<b$, almost surely, set $\kappa=b/a$ and $\rho=(\sqrt\kappa-1)/(\sqrt\kappa+1)$. Then
\[
\E_\omega\Fo(\Had_t)\le\RR_t^\star
\le\left(\frac{2\rho^t}{1+\rho^{2t}}\right)^2\RR_0.
\]
The left inequality needs no interval assumption. It is an equality if the task measures $\mu_\omega$ are almost surely proportional to one fixed measure; the optimal fixed-rule harness then equals $\Had_t$ almost surely.
\item If $\mu$ has exactly $s\le T$ positive support points, then $\RR_s^\star=0$, and the rule attains the minimum evaluation loss for almost every task of the averaging distribution. With consistent labels $y=X\wo$ it then interpolates, and its harness is $X^\top(X\Gamma X^\top)^{+}X\wo$, the interpolant in $\range X^\top$. This harness equals the full task optimum $\Gamma^{-1}\wo$ if and only if $\wo\in\range(\Gamma X^\top)$; for a fixed evaluation set, this holds for every task vector if and only if the evaluation queries span $\R^d$. No statement is made for a task whose measure $\mu_\omega$ charges points outside the support of $\mu$.
\end{enumerate}
All four claims also hold for the empirical distribution, with expectations replaced by dataset averages and $(\mu,H,h,\RR)$ replaced by $(\widehat\mu_M,\widehat H,\widehat h,\widehat\RR)$.
\end{theorem}
\begin{proof}
For $\beta\in\R^t$, $\beta^\top H_t\beta=\int(\sum_j\beta_j\lambda^j)^2d\mu$. A nonzero polynomial $\sum_{j=1}^t\beta_j\lambda^j$ is $\lambda$ times a polynomial of degree at most $t-1$, and has at most $t-1$ positive roots. At least $t$ positive support points give a positive integral. Conversely, fewer than $t$ support points give fewer than $t$ homogeneous constraints and hence a nonzero vector with zero integral. Strict convexity and the bijection $\beta\mapsto1-\sum_j\beta_j\lambda^j$ establish claim 2.

Each fixed-rule harness lies in $\Span S_t$, where $\Had_t$ minimizes the evaluation loss. Taking expectations and then minimizing proves the lower bound. The degree-$t$ Chebyshev residual on $[a,b]$ is feasible and has modulus at most $2\rho^t/(1+\rho^{2t})$, proving the upper bound. If the measures are proportional, the same residual minimizes every task and the meta-risk. The minimizing harness is unique on $\range X^\top$ by the injectivity argument above.

For claim 4, the polynomial $q(\lambda)=\prod_{j=1}^s(1-\lambda/\lambda_j)$ vanishes on the positive support. The nonnegative excess evaluation loss therefore vanishes almost surely. Interpolation needs only consistent labels. For the task-space conclusion, the interpolant in $\range X^\top$ is the unique $\theta$ there with $X\Gamma\theta=X\wo$, which is $X^\top(X\Gamma X^\top)^{+}X\wo$ because $X\wo\in\range X=\range(X\Gamma X^\top)$; it equals $\Gamma^{-1}\wo$ exactly when $\Gamma^{-1}\wo\in\range X^\top$, that is, when $\wo\in\range(\Gamma X^\top)$, and this holds for every $\wo$ if and only if $X$ has full column rank. The restriction to the averaging distribution matters. Take $n=d=2$, $\Gamma=I_2$, and $X=\mathrm{diag}(\sqrt2,\sqrt6)$, so that $K=\mathrm{diag}(1,3)$. If every training task has labels along $e_1$, the optimal residual of degree one is $q(\lambda)=1-\lambda$ and interpolates them, but on a task with $y=e_2$ it leaves the residual $-2e_2$, although $X$ is invertible: full rank makes the interpolant recover the task, and does not make a learned polynomial cancel modes absent from training. Every argument also applies to a finite average of task measures.
\end{proof}
The comparison with Chebyshev is initially with respect to the averaging distribution used in training. For an empirical dataset it is a training-task average, not automatically a new-task guarantee. A single task may have at most $n$ active modes while the pooled empirical measure may have many more; the adaptive $n$-evaluation interpolation statement is not a bound for a shared fixed rule across all tasks.

\subsection{Proof of the rate, and keys that read the feedback}\label{app:optimizationproof}
Part~2 of \cref{thm:training} rests on the following statement for the loop of \cref{sec:architecture}, whose keys are position-only.
\begin{proposition}[The closed loop attains the optimal shared risk]\label[proposition]{thm:shared}
Let the keys be position-only in every round, and train the rounds one after another to their optima. Then for every $t\le T$ the $t$-th executed harness attains the optimal shared risk,
\begin{equation}\label{eq:sandwich}
\E_\omega\Fo(\Had_t)\le\RR_t^{\rm ICH}=\RR_t^\star ,
\end{equation}
and if $H_t\succ0$, then $\theta_t=S_t\beta_t^\star$ for almost every task. Suppose in addition that the positive eigenvalues of $\Sig\Gamma$ lie in $[a,b]$, $0<a<b$, for almost every task, and set $\kappa=b/a$, $\rho=(\sqrt\kappa-1)/(\sqrt\kappa+1)$, and $\mathcal C_t(\kappa)=(2\rho^t/(1+\rho^{2t}))^2\le4\rho^{2t}$. Then $\RR_t^\star\le\mathcal C_t(\kappa)\RR_0$, and while round $t$ is trained by gradient flow on top of optimal earlier rounds, with $\lambda_+$ the smallest positive eigenvalue of the Hessian of the risk with respect to the part of $W_{K,t}^\top W_{Q,t}$ that multiplies the position codes,
\begin{equation}\label{eq:joint_main}
\RR_t^{\rm ICH}(\tau)\le\mathcal C_t(\kappa)\RR_0+e^{-2\delta\lambda_+\tau}\bigl(\RR_t^{\rm ICH}(0)-\RR_t^\star\bigr).
\end{equation}
All statements hold for empirical training after replacing expectations by averages over $\mathcal D_M$, provided $[a,b]$ contains the positive spectra of the training tasks.
\end{proposition}
The shared rule is not told $[a,b]$: training selects its steps and corrections from the observed losses, and the result is competitive, on average, with a Chebyshev rule tuned to that interval. Executing the proposals instead of separate probes loses nothing, because the trace of each executed harness reveals the executor's response to one new direction. The residual-polynomial characterization of $\RR_t^\star$ is in \cref{app:spectral}.

\begin{proof}[Proof of \cref{thm:shared}]
By the closed-loop identities of \cref{app:trace_details}, every executed harness lies in $\Span S_t$, where $\Had_t$ minimizes the evaluation loss; this gives the left inequality of \eqref{eq:sandwich} for any scores. With position-only keys, \eqref{eq:recursion} reads $y^{(t)}_\parallel=y^{(t-1)}_\parallel-\eta_tKy^{(t-1)}_\parallel-\sum_{i<t}\alpha_{t,i}\bigl(y^{(i-1)}_\parallel-y^{(i)}_\parallel\bigr)$. Hence $y^{(t)}_\parallel=q_t(K)y_\parallel$ for polynomials $q_t$ that do not depend on the task, with $q_0=1$ and
\[
q_t(\lambda)=q_{t-1}(\lambda)-\eta_t\lambda q_{t-1}(\lambda)-\sum_{i<t}\alpha_{t,i}\bigl(q_{i-1}(\lambda)-q_i(\lambda)\bigr),\qquad
\RR_t^{\rm ICH}=\frac12\int q_t^2\,d\mu ,
\]
where the second identity expands $y_\parallel$ in the eigenvectors of $K$ as in \cref{lem:looploss}. Let $m_\mu\le\infty$ be the number of positive support points of $\mu$, and first let $t\le m_\mu$. Suppose that $q_j$ has exact degree $j$ for every $j<t$, which holds for $t=1$. The polynomials $q_{i-1}-q_i$, $i<t$, vanish at zero and have exact degrees $1,\ldots,t-1$, and $\lambda q_{t-1}$ vanishes at zero and has exact degree $t$. Together they form a basis of the polynomials of degree at most $t$ that vanish at zero. As $(\eta_t,\alpha_t)$ varies, $q_t$ therefore ranges over all polynomials of degree at most $t$ with $q_t(0)=1$. By \cref{thm:meta} the optimum of the round is $\RR_t^\star$, and it is attained only at $q_t=q_t^\star$.

The minimizer $q_t^\star$ has exact degree $t$. Otherwise its optimality among polynomials of degree at most $t$ gives $\int q_t^\star\,\lambda r\,d\mu=0$ for every polynomial $r$ of degree at most $t-1$, and the choice $r=q_t^\star$ gives $\int\lambda(q_t^\star)^2d\mu=0$. Then $q_t^\star$ vanishes at $t$ distinct positive points, although its degree is at most $t-1$ and $q_t^\star(0)=1$, which is impossible. The induction therefore continues up to $m_\mu$. If $t>m_\mu$, then $\RR_{m_\mu}^\star=0$ by claim 4 of \cref{thm:meta}, and zero scores keep the risk at zero, which equals $\RR_t^\star$.

If $H_t\succ0$, then $t\le m_\mu$ by claim 1 of \cref{thm:meta}, and $q_t=q_t^\star$ means $p(\theta_t)=\sum_j\beta_{t,j}^\star K^jy=p(S_t\beta_t^\star)$. Both harnesses lie in $\range X^\top$, on which $X\Gamma$ is injective, so they coincide. The Chebyshev comparison is claim 3 of \cref{thm:meta}. Finally, with position-only keys the risk of round $t$ is the restriction of \eqref{eq:round_quadratic} to $(\eta_t,\alpha_t)$. The proof of \cref{thm:training} applies to this restriction, with $\lambda_+$ the smallest positive eigenvalue of the corresponding block of $H_t^{\rm ICH}$ and with minimum $\RR_t^\star$, which gives \eqref{eq:joint_main}. Every step also holds for an empirical average of task measures.
\end{proof}
\begin{proof}[Proof of \cref{thm:training}, part~2]
The lower bound $\E_\omega\Fo(\Had_t)\le\RR_t^{\rm ICH}$ stated after \eqref{eq:adaptive_benchmark} holds because $\theta_t\in\Span S_t$ for any parameters. For the contraction, take $\eta_t=2/(a+b)$ and $w_t=0$, which position-only keys realize. Then $y^{(t)}_\parallel=(I-\eta_tK)y^{(t-1)}_\parallel$ with $y^{(t-1)}_\parallel\in\range K$, and $|1-\eta_t\lambda|\le(\kappa-1)/(\kappa+1)$ on $[a,b]$, so $\Fo(\theta_t)\le\bigl(\frac{\kappa-1}{\kappa+1}\bigr)^2\Fo(\theta_{t-1})$ for almost every task. If the rounds before $t$ are at their optima, \cref{thm:shared} gives $\RR_t^{\rm ICH,\star}=\RR_t^\star\le\mathcal C_t(\kappa)\RR_0\le4\rho^{2t}\RR_0$, which is the second claim.
\end{proof}

\paragraph{Feedback-reading keys.}
Keys that also read the feedback (\cref{app:feedbackkeys}) contain the position-only ones, so a round with such keys trains as in part~1 of \cref{thm:training}, by the proof in \cref{app:trainingproof}, and its optimum is no larger. It also has a guaranteed gain.
\begin{proposition}[Gain from feedback]\label[proposition]{thm:gain}
Let round $t$ have feedback-reading keys, and fix any parameters of rounds $1,\ldots,t-1$. Define the feedback gain
\begin{equation}\label{eq:adaptation_gain}
\mathcal G_t=\frac1{2n}\,\E_\omega\!\left[\frac{\sum_{i<t}\ip{E_i}{y^{(t-1)}}^2}{\norm{y^{(t-1)}}^2+\sum_{i<t}\norm{E_i}^2}\right],
\end{equation}
where the ratio is zero when its denominator vanishes. Then
\begin{equation}\label{eq:gain_bound}
\RR_t^{\rm ICH,\star}\le\RR_{t-1}^{\rm ICH}-\mathcal G_t ,
\end{equation}
and both bounds of part~2 of \cref{thm:training} hold for round $t$, the second when rounds $1,\ldots,t-1$ have position-only keys at their optima.
\end{proposition}
The gain is certified by one explicit choice of scores: $\eta_t=0$, and $w_{t,i}$ equal to $\ip{E_i}{y^{(t-1)}}$ divided by the normalization of the features. This is a gradient step along the past updates, and the normalization makes its size safe for every task; the trained round is at least as good. The gain vanishes only if the earlier rounds left nothing to correct along the past updates, which a step size shared by all tasks does not achieve unless the tasks respond alike. Whether feedback-reading keys accelerate the one-layer loop is open; the added layers of \cref{thm:refinement} read the same feedback and keep the accelerated rate.
\begin{proof}
For \eqref{eq:gain_bound}, take $\eta_t=0$, $\alpha_t=0$, $u_t=0$, and $v_t=-1$ in \eqref{eq:scores}, that is, $w_t=-\bar c_t/r_t$; when $r_t=0$ the update is zero and $\bar c_t=0$. By \eqref{eq:past_quadratic} and \eqref{eq:feature_bounds},
\[
\Fo(\theta_t)=\Fo(\theta_{t-1})-\frac{\norm{\bar c_t}^2}{r_t}+\frac{\bar c_t^\top\bar A_t\bar c_t}{2r_t^2}
\le\Fo(\theta_{t-1})-\frac{\norm{\bar c_t}^2}{2r_t}.
\]
Taking expectations, the left side is at least $\RR_t^{\rm ICH,\star}$ and the right side equals $\RR_{t-1}^{\rm ICH}-\mathcal G_t$. Moreover $\mathcal G_t=0$ exactly when $\bar c_t=0$ for almost every task. By \eqref{eq:past_quadratic}, $\bar c_t$ is the gradient at $w=0$ of a convex quadratic, so it vanishes exactly when $\theta_{t-1}$ minimizes the loss over $\theta_{t-1}+\Span\{\Delta_1,\ldots,\Delta_{t-1}\}=\Span\{\theta_1,\ldots,\theta_{t-1}\}$.

The contraction in the proof of part~2 of \cref{thm:training} uses only $\eta_t$, so it holds for feedback-reading keys. If the rounds before $t$ have position-only keys at their optima, the proof of \cref{thm:shared} shows that position-only keys in round $t$ already reach $\RR_t^\star$, and feedback-reading keys include them, so $\RR_t^{\rm ICH,\star}\le\RR_t^\star\le4\rho^{2t}\RR_0$. In round $1$ the only score is $\eta_1$ and $g_0=s_1$, so both kinds of keys propose the same first harness.
\end{proof}
Feedback-reading keys help when tasks differ, as in the following family.
\begin{proposition}[Tasks that differ in scale]\label[proposition]{prop:scalar}
Suppose that $\Sig\Gamma=\lambda_\omega I_d$ with $\lambda_\omega>0$ and that labels are noiseless, $y=X\wo$. Write $q_\omega=\wo^\top\Gamma^{-1}\wo$ and assume $0<\E[(\lambda_\omega+\lambda_\omega^3)q_\omega]<\infty$. The first executed harness is $\theta_1=\eta_1g_0$ with the shared step $\eta_1=\E[\lambda_\omega^2q_\omega]/\E[\lambda_\omega^3q_\omega]$, and
\begin{equation}\label{eq:scalar_family}
\RR_1^{\rm ICH,\star}=\RR_1^\star=\frac12\left(\E[\lambda_\omega q_\omega]-\frac{(\E[\lambda_\omega^2q_\omega])^2}{\E[\lambda_\omega^3q_\omega]}\right),
\end{equation}
which is positive unless $\lambda_\omega$ takes a single value on almost every task with $\wo\ne0$. If $\lambda_\omega$ takes at most four values, then feedback-reading keys give $\RR_2^{\rm ICH,\star}=0$: the second executed harness is the exact minimizer of the evaluation loss of every task.
\end{proposition}
The first trace reveals the scale $\lambda_\omega$ through the effect of the first update, and the second proposal uses it. A shared rule cannot do this: after $t$ evaluations its residual labels are $P(\lambda_\omega)y$ for one polynomial $P$ of degree $t$ with $P(0)=1$, which vanishes at every scale only if $t$ is at least the number of scales. With five scales its second harness still has risk $0.033\,\RR_0$ in the simulation of \cref{app:tracecheck}, where the feedback-reading loop has $0.002\,\RR_0$. One added layer of \cref{thm:refinement} solves this family after the first evaluation, for any distribution of the scales (\cref{rem:scale_refine}).

\begin{proof}[Proof of \cref{prop:scalar}]
Since $\Sig\Gamma=\lambda_\omega I_d$ with $\lambda_\omega>0$, the matrix $\Sig=\lambda_\omega\Gamma^{-1}$ is positive definite and $\Gamma\Sig=\lambda_\omega I_d$. We drop the subscript $\omega$. With $y=X\wo$ we get $Ky=X\Gamma\Sig\wo=\lambda y$ and $\norm y^2/n=\wo^\top\Sig\wo=\lambda q$. The first harness $\theta_1=\eta_1g_0$ has $y^{(1)}=(1-\eta_1\lambda)y$, so
\[
\Fo(\theta_1)=\tfrac12\lambda q(1-\eta_1\lambda)^2,\qquad \RR_1^{\rm ICH}=\tfrac12\E\bigl[\lambda q(1-\eta_1\lambda)^2\bigr],
\]
which is minimized at $\eta_1=\E[\lambda^2q]/\E[\lambda^3q]>0$ with the minimum stated in \eqref{eq:scalar_family}. By the Cauchy--Schwarz inequality for the measure with density $q$, $(\E[\lambda^2q])^2\le\E[\lambda q]\,\E[\lambda^3q]$, with equality only if $\lambda$ is constant on almost every task with $q>0$, that is, with $\wo\ne0$.

For the second round write $x=\eta_1\lambda$, $\ell=\norm y^2/n$, and $D=x^2+(1-x)^2>0$. Then $E_1=xy$ and
\[
\bar A_2=x^2\ell,\qquad \bar c_2=-x(1-x)\ell,\qquad r_2=D\ell .
\]
By \eqref{eq:recursion} and \eqref{eq:scores}, with $c=\eta_2/\eta_1$, the residual $y^{(2)}$ equals $y$ times $(1-x)(1-cx)-x\bigl(\alpha_2+u_2x^2/D-v_2x(1-x)/D\bigr)$. After multiplication by $D$ this factor is
\[
P(x)=2cx^4-(v_2+u_2+2\alpha_2+4c+2)x^3+(4+3c+2\alpha_2+v_2)x^2-(3+c+\alpha_2)x+1 .
\]
Given four distinct positive numbers $x_1,\ldots,x_4$, the polynomial $\prod_{i=1}^4(x-x_i)/\prod_{i=1}^4x_i$ has constant term $1$. Matching its coefficients with those of $P$ determines $c$ from the leading coefficient, then $\alpha_2$ from the linear one, then $v_2$, and then $u_2$. If $\lambda$ takes at most four values, choose the $x_i$ to contain the values of $\eta_1\lambda$, completed by arbitrary further points. Then $y^{(2)}=0$ and $\Fo(\theta_2)=0$ for every task.
\end{proof}
\begin{corollary}[Exact termination on a finite spectral family]\label[corollary]{cor:finite_spectrum}
Let $\Lambda=\{\lambda_1,\ldots,\lambda_s\}\subset(0,\infty)$ and $T=s$. If the training measure, population or empirical, is supported on and charges every point of $\Lambda$, then the limiting final-row residual of the head with position-only keys is
$q_s^\star(\lambda)=\prod_{j=1}^s(1-\lambda/\lambda_j)$.
On every new task whose positive kernel spectrum lies in $\Lambda$, the limiting rule attains zero excess evaluation loss after $s$ evaluations. It interpolates consistent labels, and recovers $\Gamma^{-1}\wo$ when the evaluation set has full column rank.
\end{corollary}
\begin{proof}
Apply \cref{thm:meta,prop:positional}. The limiting residual vanishes on the positive spectrum of every stated new task; \cref{lem:looploss} then gives zero excess loss. This is algebraic transfer under a shared spectral support, not unrestricted statistical generalization.
\end{proof}
\begin{remark}[Fixed recombinations of probes]\label[remark]{rem:recombine}
Replacing \eqref{eq:probe} by $s_{j+1}=c_j\Sig\Gamma s_j+\sum_{i\le j}c_{ji}s_i$, with fixed constants and $c_j\ne0$, preserves the probe spans, optimal risks, and optimal harnesses. The coefficient Hessian changes by congruence. For plain powers it is a Hankel moment matrix whose smallest eigenvalue can decay rapidly with $T$. A fixed basis recombination can improve conditioning without changing the rule class. If the recombination is selected from training data, the empirical optimization result remains valid conditional on that frozen choice; a new-task concentration argument must also account for its data dependence.
\end{remark}
\subsection{Proof of the correction under shift}\label{app:shiftproof}
\begin{proof}[Proof of \cref{thm:shift}]
\emph{Part~1.} By \eqref{eq:moment} with $N=n$, the demonstration set $\{(x_k,y_k)\}_{k=1}^n$ has moment $X^\top y/n=s_1$, and repeating every example leaves the moment unchanged. By \cref{lem:looploss} with $t=1$ and $\beta=1$, $\Fo(s_1)=\frac12\int(1-\lambda)^2d\mu_\omega$, while $\Fo(0)=\frac12\int d\mu_\omega$. The measure $\mu_\omega$ is carried by positive eigenvalues of $K$, which are eigenvalues of $\Sig\Gamma$ and lie in $[a,b]$. By \eqref{eq:measure}, with $(\lambda_i,u_i)$ the positive eigenpairs of $K=X\Gamma X^\top/n$ and $u_i$ orthonormal,
\[
\Fo(s_1)=\frac1{2n}\sum_i(1-\lambda_i)^2\ip{u_i}{y}^2,\qquad
\Fo(0)=\frac1{2n}\sum_i\ip{u_i}{y}^2,
\]
which gives the weighted average and the bound. Moreover $(1-\lambda)^2>1$ on $[a,b]$ when $a>2$, so that $\Fo(s_1)>\Fo(0)$ if $\Fo(0)>0$. For a given task the loss vanishes exactly when $\lambda_i=1$ for every $i$ with $\ip{u_i}{y}\ne0$; in particular it vanishes if every positive eigenvalue equals one. Conversely, let $\lambda_i\ne1$ be a positive eigenvalue of $K$ with eigenvector $u_i$. Since $u_i\in\range K=\range X$, there is a task vector with $X\wo=u_i$; for it $\mu_\omega$ is a point mass at $\lambda_i$, and $\Fo(s_1)>0$.

\emph{Part~2.} With $y=X\wo$ we have $y_\parallel=y$ and $\Fo(\theta)=\frac1{2n}\norm{X(\Gamma\theta-\wo)}^2$, which vanishes at $\theta=\Gamma^{-1}\wo$ and, when $X$ has full column rank, only there. The rate is part~2 of \cref{thm:training}.

\emph{Part~3.} By \eqref{eq:loss_raw}, $\widehat L_\omega(\theta)=\Fo(\theta)+C_\omega\ge C_\omega$, and $C_\omega=\min_{v\in\R^d}\frac1{2n}\norm{Xv-y}^2$.
\end{proof}

\subsection{Transfer to new tasks and finite-task statistics}\label{app:transferproof}
\begin{proposition}[Transfer through the empirical trace moments]\label[proposition]{prop:transfer}
Fix $t\le T$ and the parameters of the rounds before $t$, and let $\widehat H_t^{\rm ICH},\widehat h_t^{\rm ICH}$ be the averages over $\mathcal D_M$ of the moments in \eqref{eq:round_quadratic}. Suppose $\lambda_{\min}(H_t^{\rm ICH})\ge\mu_t>0$, let $L_t=\norm{H_t^{\rm ICH}}_{\rm op}$, and let $z_t^\star$ and $\widehat z_t^\star$ minimize the population and empirical quadratics. If
\[
\norm{\widehat H_t^{\rm ICH}-H_t^{\rm ICH}}_{\rm op}\le\epsilon_H\le\mu_t/2,
\qquad \norm{\widehat h_t^{\rm ICH}-h_t^{\rm ICH}}\le\epsilon_h,
\]
set $a_t=\epsilon_h+\epsilon_H\norm{z_t^\star}$. Then
\begin{equation}\label{eq:transfer_limit}
\norm{\widehat z_t^\star-z_t^\star}\le\frac{2a_t}{\mu_t},\qquad
\RR_t^{\rm ICH}(\widehat z_t^\star)-\RR_t^{\rm ICH,\star}\le\frac{2L_ta_t^2}{\mu_t^2}.
\end{equation}
Along the empirical gradient flow of \cref{thm:training}, with rate constant $\widehat\lambda_+$ and $\widehat\Delta_0=\widehat\RR_t^{\rm ICH}(0)-\widehat\RR_t^{\rm ICH,\star}$, at every training time
\begin{equation}\label{eq:transfer_finite_time}
\RR_t^{\rm ICH}(z_t(\tau))-\RR_t^{\rm ICH,\star}
\le\frac{2L_t}{\lambda_{\min}(\widehat H_t^{\rm ICH})}
 e^{-2\delta\widehat\lambda_+\tau}\widehat\Delta_0
+\frac{4L_ta_t^2}{\mu_t^2}.
\end{equation}
\end{proposition}
\begin{proof}[Proof of \cref{prop:transfer}]
The perturbation assumption gives $\lambda_{\min}(\widehat H_t^{\rm ICH})\ge\mu_t/2$, so both quadratics have unique minimizers. Subtract the normal equations:
\[
\widehat z_t^\star-z_t^\star
=(\widehat H_t^{\rm ICH})^{-1}\bigl[(\widehat h_t^{\rm ICH}-h_t^{\rm ICH})-(\widehat H_t^{\rm ICH}-H_t^{\rm ICH})z_t^\star\bigr].
\]
Taking norms proves the first bound. The identity
$\RR_t^{\rm ICH}(z)-\RR_t^{\rm ICH,\star}=\tfrac12(z-z_t^\star)^\top H_t^{\rm ICH}(z-z_t^\star)$
proves the second. For finite time put $e=z_t(\tau)-\widehat z_t^\star$ and $f=\widehat z_t^\star-z_t^\star$. The empirical excess of round $t$ equals $\frac12e^\top\widehat H_t^{\rm ICH}e$, so \cref{thm:training} gives
$\norm e^2\le2e^{-2\delta\widehat\lambda_+\tau}\widehat\Delta_0/\lambda_{\min}(\widehat H_t^{\rm ICH})$.
Use $\tfrac12\norm{(H_t^{\rm ICH})^{1/2}(e+f)}^2\le\norm{(H_t^{\rm ICH})^{1/2}e}^2+\norm{(H_t^{\rm ICH})^{1/2}f}^2$ and \eqref{eq:transfer_limit}.
\end{proof}
\subsubsection{Finite-task statistics for one round}\label{app:finite_statistics}
The following elementary guarantee complements the deterministic perturbation result. It treats a task, including its internally dependent execution traces, as one independent observation.

\begin{corollary}[Finite-task estimation of one round]\label[corollary]{cor:finite_task_statistics}
Fix a round $t\le T$ and parameters of the rounds before $t$ that do not depend on the training tasks. Suppose tasks are independent and identically distributed, $H_t^{\rm ICH}\succeq\mu_0I$ for some $\mu_0>0$, and $\E[(1+\norm K_{\rm op})^{4T}\norm y^4]<\infty$. Then
\[
v_H^2:=\E\Bigl\lVert\tfrac1n\Phi_t^\top\Phi_t-H_t^{\rm ICH}\Bigr\rVert_F^2,\qquad
v_h^2:=\E\Bigl\lVert\tfrac1n\Phi_t^\top y^{(t-1)}-h_t^{\rm ICH}\Bigr\rVert^2
\]
are finite. For $\zeta\in(0,1)$, if
$M\ge 8v_H^2/(\mu_0^2\zeta)$, then with probability at least $1-\zeta$ the empirical matrix $\widehat H_t^{\rm ICH}$ is positive definite and
\begin{equation}\label{eq:finite_M_bound}
\RR_t^{\rm ICH}(\widehat z_t^\star)-\RR_t^{\rm ICH,\star}
\le\frac{4\norm{H_t^{\rm ICH}}_{\rm op}}{\mu_0^2M\zeta}
\bigl(v_h+v_H\norm{z_t^\star}\bigr)^2.
\end{equation}
On this event the finite-time population bound in \cref{prop:transfer} holds with
$\epsilon_H=v_H\sqrt{2/(M\zeta)}$ and $\epsilon_h=v_h\sqrt{2/(M\zeta)}$.
\end{corollary}
\begin{proof}
A variance is at most a second moment. By the bounds in the proof of \cref{thm:training}, $\norm{\Phi_t}_F$ and $\norm{y^{(t-1)}}$ are at most a constant times $(1+\norm K_{\rm op})^{T}\norm y$, so the fourth-moment assumption makes $v_H$ and $v_h$ finite. Independence and centering imply
\[
\E\norm{\widehat H_t^{\rm ICH}-H_t^{\rm ICH}}_F^2\le v_H^2/M,
\qquad \E\norm{\widehat h_t^{\rm ICH}-h_t^{\rm ICH}}^2\le v_h^2/M.
\]
Markov's inequality applied to each squared norm, followed by a union bound, gives simultaneous bounds $\norm{\widehat H_t^{\rm ICH}-H_t^{\rm ICH}}_{\rm op}\le v_H\sqrt{2/(M\zeta)}$ and $\norm{\widehat h_t^{\rm ICH}-h_t^{\rm ICH}}\le v_h\sqrt{2/(M\zeta)}$ with probability at least $1-\zeta$. If a variance is zero the corresponding bound holds almost surely. The assumed sample size makes the matrix deviation at most $\mu_0/2$, so $\widehat H_t^{\rm ICH}\succeq\mu_0I/2$. Apply \eqref{eq:transfer_limit} with
$a_t\le(v_h+v_H\norm{z_t^\star})\sqrt{2/(M\zeta)}$.
\end{proof}

The $M^{-1}$ excess-risk rate is at fixed confidence and for one round. The constants can deteriorate strongly with the round, task scale, and evaluation-set size. In particular, no independence among a task's $n$ examples is used to replace $M$ by $Mn$. The corollary requires earlier rounds that do not depend on the training tasks, for instance rounds fitted on a separate set of tasks. When all rounds are fitted on the same tasks, the errors of earlier rounds change the history that round $t$ reads, and this propagation is not analyzed here. This second-moment argument is deliberately modest; stronger tail assumptions can sharpen confidence dependence but are not required for the stated result.

\subsection{What is stored by training and deployment beyond the horizon}
\subsubsection{Why the learned object is an update rule}
The trained scores do not encode one environment or optimum. With position-only keys, round $t$ stores the residual polynomial that is optimal for the meta spectral measure, and the entries $(u_t,v_t)$ add a correction computed from the current task's feedback. Training stores the rule and deployment supplies the task-specific state. In a finite spectral family the last round's limiting polynomial annihilates every allowed spectrum, which explains transfer to new rotations, dimensions, and executors; this algebraic transfer is distinct from generalization of a rule estimated from finitely many tasks.

\subsubsection{Restarts beyond the training horizon}\label{app:restarts}
Suppose $\spec(\Sig\Gamma)\subseteq[a,b]$ and the last round of a trained loop with position-only keys has residual polynomial $q_{T}$ with
\[
\sup_{\lambda\in[a,b]}|q_{T}(\lambda)|\le\bar\rho<1.
\]
After $T$ rounds, the proposer may restart from $\theta_{T}$. The trace of $\theta_{T}$ gives the residual labels $y^{(T)}$ and their moment $g_{T}$. A new cycle of $T$ rounds runs the same scores with $y^{(T)}$ in place of $y$ and adds its updates to $\theta_{T}$. With position-only keys the scores act linearly on the residual labels, so each cycle applies $q_{T}(K)$ to the residual again. After $c$ cycles,
\[
\Fo(\theta_{cT})\le\bar\rho^{2c}\Fo(0).
\]
This permits deployment beyond the $T$ trained rounds without training further rounds. It is a conditional restart guarantee: minimizing average meta-risk does not by itself establish uniform contraction on an arbitrary spectral interval.

\begin{remark}[What is and is not learned]\label[remark]{rem:scope}
Training covers the query and key factors of each round, with the earlier rounds frozen, and the readouts of the added layers of \cref{thm:refinement}; the trace statistics, their normalization, the value projections, and the routing are fixed. The theorems cover population and finite-task full-batch gradient flow, and \cref{prop:transfer,cor:finite_task_statistics} control the transfer of one trained round under moment and conditioning assumptions. We do not prove joint training of the rounds, the propagation of estimation errors across rounds, acceleration of the one-layer loop that reads the feedback, convergence of softmax Transformers, or convergence of SGD or policy-gradient learning. No result on the evaluation loss alone guarantees performance outside a task's evaluation set.
\end{remark}

\clearpage
\section{Proof of the Refinement Theorem}\label{app:refinementproof}
We prove \cref{thm:refinement}. Fix the round $t$, the depth $L$, and the parameters of the earlier rounds and of the layer of \cref{fig:proposer} in round $t$. Then $\theta_{t-1,L}$, the updates $\Delta_1,\ldots,\Delta_t$, their effects, and the quantities \eqref{eq:refinecoords} are fixed functions of the task. Write
\[
N_t=\Bigl[\frac{E_1}{\norm{E_1}},\ldots,\frac{E_t}{\norm{E_t}}\Bigr]\in\R^{n\times t},
\]
with a zero column for a vanishing effect, so that $p(\widetilde S_t\beta)=\sqrt n\,N_t\beta$ for $\beta\in\R^t$, $\widetilde A_t=N_t^\top N_t$, and $\widetilde c_t=-N_t^\top y^{(t-1,L)}/\sqrt n$.

\subsection{The exact excess-risk identity}
\emph{Span.} By \eqref{eq:probe}, the residual moment of a harness $\theta$ is $X^\top(y-p(\theta))/n=s_1-\Sig\Gamma\theta$, which lies in $\Span S_{j+1}$ when $\theta\in\Span S_j$. Each round adds to $\theta_{t-1,L}$ combinations of its residual moment and of earlier updates, so by induction $\Delta_i\in\Span S_i$, $\theta_{t-1,L}\in\Span S_{t-1}$, and $\theta_{t-1,L}+\widetilde S_t\beta\in\Span S_t$ for every $\beta$; in particular, the executed harness $\theta_t=\theta_{t-1,L}+\Delta_t$ lies in $\Span S_t$.

\emph{Quadratic form.} Let $y^{(t-1,L)}_\parallel=y_\parallel-p(\theta_{t-1,L})$. It differs from $y^{(t-1,L)}$ by $y-y_\parallel$, which is orthogonal to $\range X$ and hence to every effect. By \eqref{eq:loss_raw},
\begin{equation}\label{eq:refine_quadratic}
\Fo(\theta_{t-1,L}+\widetilde S_t\beta)=\frac1{2n}\norm{y^{(t-1,L)}_\parallel-\sqrt n\,N_t\beta}^2
=\Fo(\theta_{t-1,L})+\beta^\top\widetilde c_t+\tfrac12\beta^\top\widetilde A_t\beta .
\end{equation}
Since $\widetilde c_t\in\range N_t^\top=\range\widetilde A_t$, the vector $\beta_t^{\rm sp}=-\widetilde A_t^+\widetilde c_t$ satisfies $\widetilde A_t\beta_t^{\rm sp}=-\widetilde c_t$, and
\begin{equation}\label{eq:refine_excess}
\Fo(\theta_{t-1,L}+\widetilde S_t\beta)-\Fo(\theta_{t-1,L}+\widetilde S_t\beta_t^{\rm sp})=\tfrac12(\beta-\beta_t^{\rm sp})^\top\widetilde A_t(\beta-\beta_t^{\rm sp}).
\end{equation}
Thus $\theta_{t-1,L}+\widetilde S_t\beta_t^{\rm sp}$ minimizes the loss over $\theta_{t-1,L}+\Span \widetilde S_t$; let $\RR_t^{\rm sp}$ be its risk. By the span statement, $\RR_t^{\rm sp}\ge\RR_t^{\rm ad}$. If $E_1,\ldots,E_t$ span $p(s_1),\ldots,p(s_t)$, then, because $p(\theta_{t-1,L})\in\Span\{p(s_1),\ldots,p(s_{t-1})\}$, the predictions of the harnesses in $\theta_{t-1,L}+\Span \widetilde S_t$ fill $\Span\{p(s_1),\ldots,p(s_t)\}$, which contains the predictions of $\Had_t$. The loss depends on a harness only through its predictions, so $\RR_t^{\rm sp}=\RR_t^{\rm ad}$.

\emph{Excess measure.} Let $(\nu_i,u_i)$ be orthonormal eigenpairs of $\widetilde A_t$ and define
\begin{equation}\label{eq:excessmeasure}
\varepsilon_t=\E_\omega\Bigl[\sum_{i:\nu_i>0}\nu_i\ip{u_i}{\beta_t^{\rm sp}}^2\delta_{\nu_i}\Bigr].
\end{equation}
Since $\widetilde c_t=-\widetilde A_t\beta_t^{\rm sp}$, the weights equal $\ip{u_i}{\widetilde c_t}^2/\nu_i$ and do not depend on the choice of the minimizer. By \eqref{eq:refine_excess} at $\beta=0$, $\varepsilon_t$ has mass $2(\RR_{t-1,L}-\RR_t^{\rm sp})$, and it lies in $(0,t]$ because $\tr\widetilde A_t\le t$. For scalar readouts $C_{\ell}=\alpha_{\ell}I_t$, \eqref{eq:refine} gives $\beta_{t,L}=\sum_{\ell}\alpha_{\ell}\widetilde A_t^{\ell+1}\beta_t^{\rm sp}$, so $\beta_{t,L}-\beta_t^{\rm sp}=-r_\alpha(\widetilde A_t)\beta_t^{\rm sp}$, and \eqref{eq:refine_excess} gives the exact identity
\begin{equation}\label{eq:scalar_identity}
\RR_{t,L}(\alpha_0I_t,\ldots,\alpha_{L-1}I_t)-\RR_t^{\rm sp}=\frac12\int r_\alpha(\nu)^2\,d\varepsilon_t(\nu),\qquad
r_\alpha(\nu)=1-\sum_{\ell=0}^{L-1}\alpha_{\ell}\nu^{\ell+1}.
\end{equation}
Scalar readouts are particular readouts, so
\begin{equation}\label{eq:refine_polybound}
\RR_{t,L}^\star-\RR_t^{\rm sp}\le\frac12\min_{\deg r\le L,\ r(0)=1}\int r^2\,d\varepsilon_t .
\end{equation}
The equality \eqref{eq:scalar_identity} is for scalar readouts; general matrix readouts can do better. Nothing here requires $\widetilde A_t$ to be invertible.

\subsection{Proof of the theorem}
\begin{proof}[Proof of \cref{thm:refinement}]
\emph{Representation.} We count depth by the number $L$ of readouts; the network below has $L+2$ attention layers. Update token $i$ stores $\pi_i$, the $i$-th column of $\widetilde S_t$, the vector $E_i/\norm{E_i}$ in separate query and key blocks, with zero for a vanishing effect, and $L+1$ workspace scalars, the $i$-th entries of vectors $v_0,\ldots,v_{L-1},b\in\R^t$ that are initially zero. The label token stores $y^{(t-1,L)}/\sqrt n$ in its key block, a zero query, a zero position code, and the value $-1$ for the first layer. A trace head reading these blocks has score $(\widetilde A_t)_{ij}$ from update token $i$ to update token $j$, so it maps a workspace vector $v$ to $\widetilde A_tv$, and score $-(\widetilde c_t)_i$ from update token $i$ to the label token. Because its query is zero, the label token attends to nothing and its workspace stays zero; with $y^{(t-1,L)}/\sqrt n$ in its query block as well, the first layer would write $-\norm{y^{(t-1,L)}}^2/n$ into it and corrupt the later layers. In the first layer, a trace head with value $-1$ on the label token and zero on the update tokens writes $v_0=\widetilde c_t$. In layer $\ell+2$, for $\ell=0,\ldots,L-2$, two heads act in parallel: a trace head with values $v_\ell$ writes $v_{\ell+1}=\widetilde A_tv_\ell$, and a readout head with scores $(C_{\ell})_{ij}=\ip{W_{Q,\ell}\pi_i}{W_{K,\ell}\pi_j}$ and values $-v_\ell$ adds $-C_\ell v_\ell$ to $b$. Layer $L+1$ adds $-C_{L-1}v_{L-1}$ in the same way, so that $v_\ell=\widetilde A_t^{\ell}\widetilde c_t$ and $b=\beta_{t,L}$. In the last layer, a head at the query token, which stores $\theta_{t-1,L}$ and alone carries the flag that this head reads, has score $b_i$ with update token $i$ and adds the columns of $\widetilde S_t$ with these weights, giving $\theta_{t,L}$. The width depends on $n$, $t$, and $L$.

\emph{Finiteness and convexity.} Since $\norm{N_t}\le\sqrt t$, we have $\norm{\widetilde A_t}\le t$ and $\norm{\widetilde c_t}^2\le t\norm{y^{(t-1,L)}}^2/n\le t\bigl(2\Fo(\theta_{t-1,L})+\norm y^2/n\bigr)$, so all risks below are finite for fixed readouts under the moment assumption of \cref{sec:trainingproc}. With the correction $\gamma=\sum_{\ell}C_{\ell}\widetilde A_t^{\ell}\widetilde c_t$, so that $\beta_{t,L}=-\gamma$, \eqref{eq:refine_quadratic} gives
\[
\Fo(\theta_{t,L})=\Fo(\theta_{t-1,L})-\widetilde c_t^\top\gamma+\tfrac12\gamma^\top\widetilde A_t\gamma,
\]
which is quadratic in the readouts, with Hessian form $\E_\omega[\gamma^\top\widetilde A_t\gamma]\ge0$.

\emph{Training (part~1).} Write $R$ for $\RR_{t,L}$ as a function of the readouts $C=(C_0,\ldots,C_{L-1})$, let $M$ be its Hessian, and let $\nabla_{\ell}=\partial R/\partial C_{\ell}$. A convex quadratic that is bounded below attains its minimum $R^\star$ at some $C^\star$, and its gradient is $M(C-C^\star)$, so expanding $C-C^\star$ in eigenvectors of $M$ gives
\[
\textstyle\sum_{\ell}\norm{\nabla_{\ell}}_F^2\ge2\lambda_+\bigl(R-R^\star\bigr)
\]
whether or not $M$ is singular. Gradient flow on the pairs moves $W_{Q,\ell}$ by $-W_{K,\ell}\nabla_{\ell}^\top$ and $W_{K,\ell}$ by $-W_{Q,\ell}\nabla_{\ell}$, so it conserves $W_{Q,\ell}W_{Q,\ell}^\top-W_{K,\ell}W_{K,\ell}^\top\succeq\delta I_t$. Every $W_{Q,\ell}$ then has squared singular values at least $\delta$, and
\[
\textstyle\frac{d}{d\tau}R=-\sum_{\ell}\bigl(\norm{W_{K,\ell}\nabla_{\ell}^\top}_F^2+\norm{W_{Q,\ell}\nabla_{\ell}}_F^2\bigr)\le-\delta\sum_{\ell}\norm{\nabla_{\ell}}_F^2\le-2\delta\lambda_+\bigl(R-R^\star\bigr).
\]
Gr\"onwall gives \eqref{eq:refinement_flow}. The parameters move at speed $(-\frac{d}{d\tau}R)^{1/2}$, and the two displays give $\frac{d}{d\tau}(R-R^\star)^{1/2}\le-(\delta\lambda_+/2)^{1/2}(-\frac{d}{d\tau}R)^{1/2}$, so the path has length at most $\bigl(2(R(0)-R^\star)/(\delta\lambda_+)\bigr)^{1/2}$. The flow therefore exists for all time and converges, and its limit is a minimizer because $R\to R^\star$. These are deterministic quadratic arguments and apply to empirical averages as well.

\emph{Depth helps (part~2).} The incoming harness $\theta_{t-1,L}$ and the update $\Delta_t$ are fixed, and only the number $\ell$ of readouts of round $t$ varies. Zero readouts give $\theta_{t-1,L}$, and a zero final readout embeds depth $\ell$ into depth $\ell+1$. Every refined harness lies in $\theta_{t-1,L}+\Span \widetilde S_t\subseteq\Span S_t$, where $\Had_t$ is optimal. This gives the chain. At depth one, $C_0=\zeta I_t$ changes the risk by $-\zeta\E_\omega\norm{\widetilde c_t}^2+\frac{\zeta^2}2\E_\omega[\widetilde c_t^\top\widetilde A_t\widetilde c_t]$, which is negative for small $\zeta>0$ unless $\widetilde c_t=0$ almost surely. For the limit, $\varepsilon_t$ is finite with no mass at zero and lies in $(0,t]$. Given $\zeta>0$, choose $a\in(0,t)$ with $\varepsilon_t((0,a))\le\zeta$. Chebyshev residuals on $[a,t]$ are bounded by one on $[0,t]$ and tend to zero uniformly on $[a,t]$, so \eqref{eq:refine_polybound} with $\ell$ readouts gives $\limsup_\ell(\RR_{t,\ell}^\star-\RR_t^{\rm sp})\le\zeta/2$. Letting $\zeta\downarrow0$ gives $\RR_{t,\ell}^\star\to\RR_t^{\rm sp}$, which equals $\RR_t^{\rm ad}$ when the effects span the probe predictions.

\emph{Adaptation to each task (part~3).} Under the conditions of the first claim, $\RR_t^{\rm sp}=\RR_t^{\rm ad}$ and $\varepsilon_t$ lies in $[a',b']$. The Chebyshev residual of degree $L$ on $[a',b']$ satisfies $r(\nu)^2\le4\rho'^{2L}$ there, with $\rho'=(\sqrt{\kappa'}-1)/(\sqrt{\kappa'}+1)$. With \eqref{eq:refine_polybound} and the mass of $\varepsilon_t$ this gives \eqref{eq:heterorate}. Now let these conditions hold in every round, with the readouts at their optimum. Since $\log\frac{1+x}{1-x}\ge2x$ for $x=1/\sqrt{\kappa'}\in(0,1)$, the factor $\delta_L=4\rho'^{2L}$ satisfies $\delta_L\le4e^{-4L/\sqrt{\kappa'}}\le\rho^2/2$ under the stated depth. With every round at its optimum, \eqref{eq:heterorate} reads $\RR_{t,L}\le(1-\delta_L)\RR_t^{\rm ad}+\delta_L\RR_{t-1,L}$, where $\RR_{0,L}=\RR_0$. The benchmark does not depend on the loop, and part~2 of \cref{thm:training}, with the lower bound below \eqref{eq:adaptive_benchmark}, gives $\RR_t^{\rm ad}\le4\rho^{2t}\RR_0$. If $\RR_{t-1,L}\le8\rho^{2(t-1)}\RR_0$, which holds for $t=1$, then
\[
\RR_{t,L}\le\rho^{2t}\RR_0\Bigl(4(1-\delta_L)+\frac{8\delta_L}{\rho^2}\Bigr)\le8\rho^{2t}\RR_0,
\]
because $\delta_L\le\rho^2/2$. Induction over $t\le T$ completes the proof.
\end{proof}

\begin{remark}[Variants and scope]\label[remark]{rem:refinescope}
Two variants are used in \cref{sec:experiments}. First, the layers may start from any harness $\theta_{t-1,L}+\widetilde S_t\bar\beta$ that the traces determine and whose loss is at most $\Fo(\theta_{t-1,L})$ for every task, such as the executed harness $\theta_t=\theta_{t-1,L}+\Delta_t$ with its step reset to the minimizer of the task's loss along $\Delta_t$, which is the ratio $\ip{E_t}{y^{(t-1,L)}}/\norm{E_t}^2$; with this starting point fixed the risk remains quadratic in the readouts, and the proof holds with $\widetilde c_t$ replaced by the gradient $\widetilde A_t\bar\beta+\widetilde c_t$ at that harness. Second, the correction $\widetilde S_t\beta_{t,L}$ may be rescaled by the step that minimizes each task's loss along it, which the traces determine because $p$ is linear; this cannot increase the loss of any task, so every upper bound on the risk that is reached remains valid, and it leaves the trained readouts unchanged. The rescaling is applied after training, and both steps are set to zero when their direction has no effect on the predictions; part~1 of \cref{thm:refinement} and \eqref{eq:refinement_flow} concern the quadratic risk before the rescaling. The updates in $\widetilde S_t$ may also be replaced by any directions whose predictions the traces determine, such as the probes, when the traces determine their predictions.

The division by $\norm{E_i}$ is not computed by linear attention; it is a fixed normalization of the tokens. Without it, the reduced spectra of Gaussian tasks have unbounded scale, and the limit in part~2 would need a spectral bound. The constants $a'$ and $b'$ describe the realized loop and are not implied by $[a,b]$. Whether keys that read the feedback (\cref{app:feedbackkeys}) accelerate the one-layer loop without the added layers remains open.
\end{remark}

\begin{remark}[Tasks that differ in scale]\label[remark]{rem:scale_refine}
In the family of \cref{prop:scalar}, $\Sig\Gamma=\lambda_\omega I_d$ and $y=X\wo$, so that $Ky=\lambda_\omega y$. The first round starts from $\theta_{0,L}=0$; let it propose $\Delta_1=\eta_1g_0$ with any $\eta_1\ne0$. A task with $y=0$ has zero loss from the start. Otherwise $E_1=\eta_1\lambda_\omega y$, so $N_1=\pm y/\norm y$ with the sign of $\eta_1$, $\widetilde A_1=1$, and $\widetilde c_1=\mp\norm y/\sqrt n$. One added layer with readout $C_0=1$ gives $\beta_{1,1}=-\widetilde c_1$, and the harness $\theta_{1,1}$ that it hands over has predictions $\sqrt n\,N_1\beta_{1,1}=y$. Hence $\RR_{1,1}^\star=0$ for any distribution of the scales: the layer performs the exact line search along the first update, which the trace of that update determines. As noted after \cref{prop:scalar}, the loop of \cref{thm:training} reaches zero risk only after as many evaluations as there are scales among the tasks with $y\ne0$.
\end{remark}

\begin{remark}[The refined loop can be slower]\label[remark]{rem:refine_slower}
\Cref{thm:refinement} compares each round with the harness from which that round starts, not with the loop of \cref{thm:training}, and the refined loop can need more evaluations. Let $n=d=2$, $\Gamma=I_2$, and $X=\mathrm{diag}(\sqrt2,\sqrt8)$, so that $K=\mathrm{diag}(1,4)$, $\kappa=4$, and $\rho=1/3$. Draw $p$ uniformly from $\{0.6,0.8,0.9\}$, let $u=(\sqrt{1-p},\sqrt p)^\top$ and $v=(\sqrt p,-\sqrt{1-p})^\top$, and let the labels be $y=K^{-1}u$. With every round at its optimum, the loop of \cref{thm:training} has zero risk after two evaluations by \cref{thm:shared}, because the residual polynomial $(1-\lambda)(1-\lambda/4)$ vanishes at both eigenvalues. Now add $L=2$ matrix readouts to every round, without the step sizes of \cref{rem:refinescope}, and let every proposal and every readout be at its optimum. The first update has effect $\eta_1u$ with $\eta_1=\E[u^\top y]=0.425$, and the first readouts hand over the projection of $y$ on $u$ for every task, which leaves the residual labels $r=\frac34\sqrt D\,v$ with $D=p(1-p)$. The effect of the second update is a combination of $Kr$ and $u$ shared by all tasks; since $u^\top r=0$, it is proportional to $Kr-\E[u^\top Kr]\,u$, which has coordinates proportional to $(a,b)$ in the basis $(u,v)$, with $a=3(\E D-D)$ and $b=\sqrt D\,(4-3p)>0$. Hence $\widetilde A_2$ has off-diagonal entry $h=a/\sqrt{a^2+b^2}$, which takes the values $-0.209$, $0.016$, and $0.491$. The two effects span the probe predictions, the eigenvalues $1\pm h$ lie in $[1/2,3/2]$, as does the eigenvalue of round one, and with $\kappa'=3$ the depth condition of part~3 reads $L\ge\frac{\sqrt3}4\log72\approx1.85$, so it holds. Here $\widetilde c_2=(0,c)^\top$ with $c\ne0$, and two readouts give $\beta_{2,2}=-(C_0+C_1\widetilde A_2)\widetilde c_2$, whose second entry is $c$ times an affine function of $h$. Zero loss requires $\beta_{2,2}=-\widetilde A_2^{-1}\widetilde c_2$, whose second entry is $-c/(1-h^2)$, and a strictly concave function of $h$ agrees with an affine one at no more than two points. The optimal risk of round two is therefore positive: $\RR_{2,2}^\star=1.2\times10^{-3}\,\RR_0$, against zero without the readouts, although the readouts help in round one ($0.327\,\RR_0$ against $0.358\,\RR_0$). The bound \eqref{eq:heterorate} holds with ratio $3.7\times10^{-3}$, against the factor $2.1\times10^{-2}$. The step sizes of \cref{rem:refinescope}, which the experiments use, are not part of this example.
\end{remark}

\clearpage
\section{Proofs for Held-Out Performance and the Adaptive Benchmark}\label{app:heldoutproof}
\subsection{The sample-limited learned-proposer guarantee}
Throughout this appendix, labels are noiseless, $y=X\wo$, and performance on independent queries with second moment $\Sigma_\star\in\SPD^d$ is measured by the held-out loss
\begin{equation}\label{eq:heldout}
F_\star(\theta)=\frac12\E\bigl(\widehat y_\theta(x)-\ip{\wo}{x}\bigr)^2
=\frac12(\Gamma\theta-\wo)^\top\Sigma_\star(\Gamma\theta-\wo).
\end{equation}
The task-adaptive benchmark reaches zero evaluation loss within $r=\rank X\le\min\{n,d\}$ evaluations, at the terminal harness
\begin{equation}\label{eq:terminal_main}
\theta_\infty=X^\top(X\Gamma X^\top)^+y,
\end{equation}
and the same formula holds for any learned or refined output that interpolates. Every executed harness and every refined combination lies in $\range X^\top$, and the following statement applies to any training time and any coefficients in this architecture.
\begin{proposition}[Sample-limited held-out performance of learned proposers]\label[proposition]{cor:isotropic}
Let $\Gamma=\gamma I_d$, $\gamma>0$, and $\Sigma_\star=I_d$. Let $\Pi_X\in\R^{d\times d}$ be the Euclidean orthogonal projector onto $\range X^\top$. Every harness $\theta\in\Span S_t$, in particular every harness that the loop executes or refines, at any training time, satisfies
\begin{equation}\label{eq:learned_heldout}
F_\star(\theta)=\frac12\norm{\gamma\theta-\Pi_X\wo}^2
+\frac12\norm{(I-\Pi_X)\wo}^2.
\end{equation}
For a fixed task vector $\wo$ and independent $\mathcal N(0,I_d)$ evaluation queries with $n<d$,
\begin{equation}\label{eq:learned_floor}
\E_X F_\star(\theta)\ge(1-n/d)F_\star(0).
\end{equation}
The output may depend on the execution traces and on a previously trained rule. Equality holds for the terminal interpolant $\theta_\infty$ of \eqref{eq:terminal_main}, yielding $\E_XF_\star(\theta_\infty)=(1-n/d)F_\star(0)$.
\end{proposition}
The first term in \eqref{eq:learned_heldout} is the error within the observed query span. The second is the task component missing from that span, which this history-combination architecture cannot change. The lower bound is not a claim about all Transformers or all possible ways of choosing harnesses.
\begin{proof}[Proof of \cref{cor:isotropic}]
Every fixed or residual probe is $X^\top$ times a vector, so all learned and refined combinations belong to $\range X^\top$. The vectors $\gamma\theta-\Pi_X\wo$ and $(I-\Pi_X)\wo$ are orthogonal. Pythagoras gives \eqref{eq:learned_heldout} for every trace realization and every choice of coefficients. For Gaussian queries, the row space of $X$ is a uniformly distributed $n$-dimensional subspace, so $\E_X\norm{(I-\Pi_X)\wo}^2=(1-n/d)\norm{\wo}^2$. This gives the lower bound without any independence requirement between the coefficients and the evaluation data. At interpolation, $\gamma\theta_\infty=\Pi_X\wo$, so the first term is zero.
\end{proof}
The decomposition holds pointwise for each evaluation set. Neither the learned coefficients nor the refinement readouts need to be independent of that set. The expectation formula assumes a fixed underlying task vector and Gaussian evaluation queries, so its missing-direction term is computed under a uniformly distributed row space.

\subsection{Residual exploration and the terminal interpolant}\label{app:finite_theory}
Throughout this subsection labels are noiseless, $y=X\wo$, and $r=\rank X$. For nontrivial loss ratios assume $y\ne0$; if $y=0$, the empty harness interpolates and the terminal formulas still hold.

Starting from $\theta_0=0$, the adaptive proposer forms the least-squares optimum over its current history and evaluates the residual probe
\begin{equation}\label{eq:finite_probe}
s_{t+1}=\frac1nX^\top\bigl(y-p(\theta_t)\bigr)
=\frac1n\sum_{k=1}^n\bigl(y_k-\widehat y_{\theta_t}(x_k)\bigr)x_k.
\end{equation}
Its prediction spans coincide with those of the probes \eqref{eq:probe} until interpolation: both generate $\Span\{Ky,\ldots,K^ty\}$. They differ in how their coefficients are chosen. Let $\lambda_1\ge\cdots\ge\lambda_r>0$ be the positive eigenvalues of $K$, and set $\kappa_n=\lambda_1/\lambda_r$ and $\rho_n=(\sqrt\kappa_n-1)/(\sqrt\kappa_n+1)$. For $r=d$, $\kappa_n$ is the condition number of $\Gamma^{1/2}\Sig\Gamma^{1/2}$.

Held-out loss is defined in \eqref{eq:heldout}.

\begin{theorem}[Finite evaluation sets]\label{thm:finite}
For noiseless labels and $\rank X=r$, the adaptive proposer \eqref{eq:finite_probe} started from the empty harness has the following properties.
\begin{enumerate}
\item After $t$ evaluations, $\Fo(\theta_t)/\Fo(0)\le(2\rho_n^t/(1+\rho_n^{2t}))^2$ whenever $\Fo(0)>0$.
\item The evaluation loss is zero within $r\le\min\{n,d\}$ evaluations.
\item The terminal harness is the minimum-$\Gamma$-norm interpolant,
\[
\theta_\infty=X^\top(X\Gamma X^\top)^+y
=\arg\min\{\theta^\top\Gamma\theta:X\Gamma\theta=y\}.
\]
Its prediction is $\widehat y_{\theta_\infty}(x)=n^{-1}x^\top\Gamma X^\top K^+y$, the interpolant for kernel $(x,x')\mapsto x^\top\Gamma x'$.
\item With $\Pi=\Gamma X^\top(X\Gamma X^\top)^+X$,
\[
F_\star(\theta_\infty)=\tfrac12\wo^\top(I-\Pi)^\top\Sigma_\star(I-\Pi)\wo.
\]
It is zero when $r=d$, and is positive for $r<d$ unless $\wo\in\range(\Gamma X^\top)$.
\item If $r=d$, then $F_\star(\theta)\le\lambda_{\max}(\Sig^{-1}\Sigma_\star)\Fo(\theta)$ for every harness.
\end{enumerate}
\end{theorem}
\begin{proof}
Let $e_t=y-p(\theta_t)$. The next probe has prediction $p(s_{t+1})=Ke_t$. Since $\Gamma\succ0$, $\range K=\range X$ contains $y$, every recorded prediction, and every residual. The normal equations give $e_t\perp p(s_j)$ for $j\le t$. If $e_t\ne0$ and $Ke_t$ were in the span of previous predictions, then $e_t^\top Ke_t=0$, implying $Ke_t=0$ and contradicting $e_t\in\range K\setminus\{0\}$. Thus rank increases until interpolation. Induction gives the prediction span $\Span\{Ky,\ldots,K^ty\}$, and
\[
\norm{e_t}=\min\{\norm{q(K)y}:\deg q\le t,\ q(0)=1\}.
\]
The spectral bound and the Chebyshev residual prove claim 1. A residual polynomial vanishing at the distinct nonzero eigenvalues gives claim 2.

Every probe lies in $\range X^\top$, so at termination $\theta_\infty=X^\top b$ with $X\Gamma X^\top b=y$. The matrices $X\Gamma X^\top$ and $X^\top$ have the same null space, yielding $\theta_\infty=X^\top(X\Gamma X^\top)^+y$. The minimum-$\Gamma$-norm constrained solution is characterized by belonging to $\range X^\top$, proving claim 3; use $(X\Gamma X^\top)^+=K^+/n$ for the prediction formula. Since $v(\theta_\infty)=\Pi\wo$ and $\Pi$ projects onto $\range(\Gamma X^\top)$, claim 4 follows. For claim 5, apply
$\delta^\top\Sigma_\star\delta\le\lambda_{\max}(\Sig^{-1/2}\Sigma_\star\Sig^{-1/2})\delta^\top\Sig\delta$ to $\delta=v(\theta)-\wo$.
\end{proof}
The theorem explains an optimization--generalization distinction even without label noise. For $n\ge d$ spanning queries, exact optimization recovers the task, although a poorly conditioned sample can require more evaluations. For $n<d$, evaluation loss can vanish rapidly without identifying the task outside the evaluation span. Up to the normalization of the harness moment, the terminal configuration uses the evaluation inputs with labels $K^+y$; all harnesses satisfying $X\Gamma\theta=y$ have the same execution trace.

The terminal formula also applies to a learned or refined output whenever it attains zero evaluation loss: every such output lies in $\range X^\top$, and the interpolant is unique within that subspace. It does not imply that a shared learned rule interpolates each task within $n$ evaluations.

\clearpage
\section{Experimental Protocols and Numerical Checks}\label{app:experiments}
Unless stated otherwise, runs use float64 arithmetic with fixed seeds. Reported gaps are evaluated values of $\Fo(\theta)/\Fo(0)$, not clipped to theorem bounds, and averages are ratios of summed losses, $\sum_\omega\Fo(\theta_t)/\sum_\omega\Fo(0)$.

\subsection{Executor, harnesses, and traces}\label{app:executor}
The executor is the one-layer linear self-attention model with the trained parameters of \citet[Theorem 4]{zhang2024}, for prompt length $N=2d$ and a pretraining covariance $\Sigma_{\mathrm{pre}}$ with a random rotation and eigenvalues geometrically spaced in $[1,10]$. Its preconditioner $\Gamma=\bigl((1+N^{-1})\Sigma_{\mathrm{pre}}+N^{-1}\tr(\Sigma_{\mathrm{pre}})I_d\bigr)^{-1}$ has condition number about $4.05$, and one executor is drawn per dimension. The forward pass is literal: demonstration tokens $(\bar x_i,\bar y_i)$ and the query token $(x,0)$ enter the layer, and the label coordinate of the query is read out. $\Gamma$ is used only to build tasks and to check results, never as proposer input.

A task has $\Sig=\Gamma^{-1/2}U\diag(\lambda)U^\top\Gamma^{-1/2}$ with Haar $U$, so that $\Sig\Gamma$ has eigenvalues $\lambda$, and $\wo\sim\mathcal N(0,I_d/d)$. A harness is an array of $N$ demonstrations: moment $\theta$ is realized by replacing the first demonstration of an empty configuration, with inputs from $\mathcal N(0,\Sig)$ and zero labels, by $(N\theta,1)$. Unless stated otherwise, the evaluation queries are $\sqrt d\,\Sig^{1/2}q_k$ for a random orthonormal basis $(q_k)$, with noiseless labels, so their second moment is exactly $\Sig$.

\subsection{One-layer loop}\label{app:loop}
\paragraph{Feedback-reading loop on small problems.}\label{app:tracecheck}
These problems compare the position-only keys of \cref{sec:architecture} with the feedback-reading keys of \cref{app:feedbackkeys}, at $(d,T,n)\in\{(5,3,3),(5,3,12),(8,4,4),(8,4,20)\}$, with the executor of \cref{app:executor}. The rows of $X$ are drawn from $\mathcal N(0,Q\Lambda Q^\top)$ with Haar $Q$ and $\Lambda$ log-uniform on $[0.3,3]$ for each task, and the labels are $y=X\wo$ with $\wo\sim\mathcal N(0,I_d/d)$. The rounds are fitted one after another by least squares on $8000$ training tasks, which by \cref{thm:training} is a limit of each round's gradient flow, and the loop runs on $8000$ new tasks (\cref{tab:trace}). With feedback-reading keys the guaranteed gain of \cref{thm:gain}, $\widehat{\mathcal G}_2/\widehat\RR_0$, is $0.091$, $0.068$, $0.083$, and $0.055$ in the four settings. On new tasks these keys lower the risk of every round after the first, by $15\%$ to $39\%$ except in the last round of $(8,4,20)$, where the reduction is $4\%$; the first round is the same for both, because no response has been observed yet. In $(8,4,4)$ the risk of the feedback-reading loop on new tasks rises in the last round, from $0.071$ to $0.080$, while its training risk falls from $0.064$ to $0.041$ and its median on new tasks from $0.066$ to $0.040$: with $n=4<d=8$ a few tasks dominate the mean.
For the scale family of \cref{prop:scalar}, $\Sig\Gamma=\lambda_\omega I_d$ with $d=5$ and $n=8$, and the evaluation queries are the rows of $\sqrt n\,Q\Sig^{1/2}$ for an $n\times d$ matrix $Q$ with orthonormal columns, so that their second moment is exactly $\Sig$ and $Ky=\lambda_\omega y$. Both rounds are fitted by least squares on $20{,}000$ tasks and run on $20{,}000$ new tasks, with $\lambda_\omega$ uniform on $\{0.5,2\}$, $\{0.5,1,2\}$, $\{0.4,0.8,1.5,2.5\}$, or $\{0.4,0.7,1.1,1.7,2.5\}$, or log-uniform on $[0.3,3]$. With feedback-reading keys the second executed harness has relative risk below $10^{-23}$ for two to four values, $2.0\times10^{-3}$ for five, and $6.8\times10^{-3}$ for log-uniform scales, against $10^{-28}$, $0.016$, $0.034$, $0.033$, and $0.049$ with position-only keys. The first-round training risk agrees with \eqref{eq:scalar_family} to four decimal places in all five cases.

\begin{table}[ht]
\centering\small
\caption{Risk of the $t$-th executed harness on new tasks relative to the empty harness, $\E\Fo(\theta_t)/\E\Fo(0)$, for the loop with position-only keys and with feedback-reading keys, and for the task-adaptive benchmark \eqref{eq:adaptive_benchmark}.}\label{tab:trace}
\begin{tabular}{llcccc}
\hline
$(d,T,n)$ & & $t=1$ & $t=2$ & $t=3$ & $t=4$\\
\hline
$(5,3,3)$ & position-only keys & $0.369$ & $0.199$ & $0.120$ & \\
 & feedback-reading keys & $0.369$ & $0.130$ & $0.073$ & \\
 & benchmark & $0.120$ & $0.016$ & $0.000$ & \\
$(5,3,12)$ & position-only keys & $0.356$ & $0.187$ & $0.120$ & \\
 & feedback-reading keys & $0.356$ & $0.149$ & $0.087$ & \\
 & benchmark & $0.187$ & $0.050$ & $0.013$ & \\
$(8,4,4)$ & position-only keys & $0.319$ & $0.167$ & $0.111$ & $0.108$\\
 & feedback-reading keys & $0.319$ & $0.122$ & $0.071$ & $0.080$\\
 & benchmark & $0.142$ & $0.028$ & $0.005$ & $0.000$\\
$(8,4,20)$ & position-only keys & $0.328$ & $0.169$ & $0.106$ & $0.075$\\
 & feedback-reading keys & $0.328$ & $0.143$ & $0.085$ & $0.072$\\
 & benchmark & $0.216$ & $0.070$ & $0.025$ & $0.009$\\
\hline
\end{tabular}
\end{table}

\paragraph{Gradient descent on the rounds.}\label{app:flowcheck}
The curves of \cref{thm:training} in \cref{fig:refinement}a use the layer of \cref{fig:proposer} in the setting $(d,T,n)=(5,3,3)$ above, on $8000$ training tasks. Each round is trained by full-batch gradient descent, a forward Euler discretization of the gradient flow, with step sizes between $0.010$ and $0.039$ and between $217$ and $5218$ steps. The earlier rounds are frozen after training with Adam, with risks within a relative $10^{-5}$ of their optima. The Hessian of the empirical risk with respect to $W_{K,t}^\top W_{Q,t}$ is positive definite, with $\lambda_+=1.14$, $0.342$, and $0.115$ in rounds one to three. Each round is run from five initializations with $\delta=1$ in \eqref{eq:unbalanced_round}: four with $m=4$ and entries of $W_{K,t}(0)$ drawn from $\mathcal N(0,0.3^2)$, and one with $m=1$, a unit query, and $W_{K,t}(0)=0$; the figure shows the first. Each run has a fixed length and no convergence test: it stops when the rescaled time $2\delta\lambda_+\tau$ reaches $12$, where the bound \eqref{eq:round_flowrate} is $e^{-12}\approx6\times10^{-6}$ times its initial value. This bound is for the gradient flow; after $k$ steps of size $\eta$ it is evaluated at time $k\eta$, as a reference for the discrete run. The excess risk is below it after every step $k\ge1$. Their ratio is largest after the first step, where it is at most $0.989$ in the twelve runs with $m=4$ and $0.999$, $0.993$, and $0.990$ in the three with $m=1$, and it decreases afterwards. In all fifteen runs the excess risk decreases at every step until it is below $10^{-12}$ times its initial value, and the conserved quantity drifts by at most $8.0\times10^{-3}$, an effect of the discretization.

\subsection{Refinement in every round}\label{app:refinement}
These are the protocols of \cref{sec:exprefinement} and \cref{fig:refinement}.

\paragraph{Tasks and training.}
Tasks follow the random-spectrum family of \cref{sec:exprefinement} at $d=n=32$: the eigenvalues of $\Sig\Gamma$ are $1$, $\kmis=100$, and log-uniform draws between them, with a Haar rotation and a Gaussian task vector. In every round the layer of \cref{fig:proposer} proposes the update. For speed, panels (b)--(d) of \cref{fig:refinement} train with Adam instead of the gradient flow of the theorems, one round after another with the earlier rounds frozen, on $8000$ training tasks. The layer of \cref{fig:proposer} has position-only keys and factored weights $W_{Q,t}\in\R^4$ and $W_{K,t}\in\R^{4\times t}$, initialized with $\norm{W_{Q,t}}^2-\norm{W_{K,t}}_F^2=1$. Its loss is the loss of the round as predicted from the recorded traces, averaged over the training tasks; it uses $p(g_{t-1})$, which costs one further evaluation per round in training only. Adam runs for $1500$ steps with batch size $1024$ and peak learning rate $2\times10^{-2}$, warmed up over $100$ steps and decayed by a cosine schedule to $1\%$ of the peak, with gradient clipping at norm $1$. During training the features are normalized and whitened with their Gram matrix over the training tasks; this is a reparametrization, and the trained layer is an ordinary set of scores. The added layers act on the normalized predictions of the executed directions, as in \eqref{eq:refinecoords}, with scalar readouts $C_\ell=\alpha_\ell I_t$ expressed in a Chebyshev polynomial basis of $\widetilde A_t/t$, whose spectrum lies in $[0,1]$; this basis spans the same space as the powers in \eqref{eq:refine}. Each $\alpha_\ell$ is factored into two scalars, initialized at one and zero, and trained in the same way for every depth $L$. After training, each round with added layers uses both step sizes of \cref{rem:refinescope}, which are ratios of trace inner products; the loop without added layers uses no per-task step size, so its scores are the same for every task. On the training tasks, the risk reached by Adam exceeds the least-squares optimum of the round by a relative $3.6\times10^{-5}$ at most for the layer of \cref{fig:proposer} without added layers, $6.1\times10^{-5}$ with them, and $2.8\times10^{-5}$ for the readouts with $L=16$.

\paragraph{Evaluation and depth.}
In panels (b) and (c) the loops are trained for $25$ rounds and run on $1000$ new tasks, with one harness evaluation per round; the added layers use none. With added layers, the reported gap is that of the handed-over harness $\theta_{t,L}$, measured by one execution that the loop does not use and that is not counted; the loss predicted from the traces differs from it by at most $3\times10^{-5}$ of the largest task loss of the round. The median gap first falls below $10^{-4}$ after $19$ evaluations without added layers, after $19$, $20$, $15$, $14$, and $14$ with $L=1,2,4,8,16$, and after $14$ for the task-adaptive optimum, a per-task least-squares fit over the span of the first $t$ probes; it has a trace-only form (\cref{app:trace_details}) and is computed here with $\Gamma$, as a reference. Chebyshev iteration is the recurrence of \citet[Algorithm~12.1]{saad2003}, told the interval $[1,100]$ and started from $\theta=0$, with one evaluation per iteration; it is not trained, and when run for $40$ evaluations on the same tasks its median gap is $1.013\times10^{-4}$ after $25$ and first falls below $10^{-4}$ after $26$. On each task, $\kappa'$ is the ratio of the largest to the smallest positive eigenvalue of $\widetilde A_t$ in the loop that is run; at $t=15$ its median over the test tasks is about $2.4\times10^8$ with $L=2$ and $12.4$ with $L=16$.

\paragraph{Training dynamics.}
In \cref{fig:refinement}a, the curves of \cref{thm:training} are the three rounds of \cref{app:flowcheck}. The curves of \cref{thm:refinement} are rounds two to four at $d=n=32$ in the random-spectrum family, with one refinement layer in every round. The round being trained has the matrix readout $C_0$ and no further step size, so its loss is exactly $\RR_{t,L}$ of \cref{thm:refinement}; it is trained by full-batch gradient descent from \eqref{eq:refine_init} with $\delta=1$, on recorded traces only, with step sizes $8.9\times10^{-4}$, $1.7\times10^{-3}$, and $2.3\times10^{-3}$ and $421$, $102{,}577$, and $775{,}472$ steps. The earlier rounds are frozen at scalar readouts trained with Adam, with the step sizes of \cref{rem:refinescope}, which \cref{thm:refinement} allows, since it holds for any parameters of the earlier rounds. The objective of these curves is the empirical risk on the first $4000$ of the $8000$ training tasks, and its Hessian, $\lambda_+$, minimum, and gradients are computed on the same tasks, so the curves and the bound refer to one function; the earlier rounds are trained on all $8000$ tasks. Eigenvalues of the Hessian below $10^{-14}$ times the largest one are counted as zero. There are two in round two and three in round three, all below $10^{-16}$ times the largest, while the other eigenvalues are above $10^{-3}$ times the largest, and none in round four; the smallest positive eigenvalues are $\lambda_+=16.05$, $0.0340$, and $0.00341$. The runs have the length of \cref{app:flowcheck}, and the excess risk is below the bound \eqref{eq:refinement_flow}, evaluated in the same way, after every step: the ratio is largest after the first step, $0.996$, $0.977$, and $0.985$, and the excess risk decreases at every step while it is above $10^{-10}$ times its initial value. Time is rescaled by $2\delta\lambda_+$. When the earlier rounds have sixteen layers instead, the Hessian of the same matrix readout $C_0$ has $\lambda_+=6.6\times10^{-12}$ in round three and $8.5\times10^{-9}$ in round four, against largest eigenvalues of about $5.7$ and $2.5$; both are above the threshold, the first by a factor of $116$, so the rate guaranteed by \eqref{eq:refinement_flow} is too slow to observe; the other panels therefore use the Adam training above.

\paragraph{Softmax Transformers.}
In \cref{fig:refinement}c, a softmax Transformer with $2$, $4$, or $8$ layers replaces the added layers in every round. It has width $64$, four heads, pre-layer normalization, GELU feed-forward blocks of width $256$, a final layer normalization with a linear output head, and bidirectional attention without a causal mask; its forward pass runs in float32. Token $i$ holds row $i$ of $\widetilde A_t$, the entry $\widetilde c_{t,i}/\norm{\widetilde c_t}$, and a one-hot position code, $51$ coordinates in all, and this code is the only positional information. The network does not predict the update directly: each token outputs a scalar correction to the gradient direction $\widetilde c_t$, the corrected direction is scaled by the exact step size of \cref{rem:refinescope}, and the layer of \cref{fig:proposer} proposes each update, as for the refinement layers. It is trained on $50{,}000$ tasks, rather than the $8000$ used for the linear layers, with a per-task normalized loss rather than the average loss, by Adam for $3000$ steps per round with batch size $512$, peak learning rate $10^{-3}$, $200$ warmup steps, cosine decay, and gradient clipping at norm $1$, warm-started from the previous round. All three depths reach $10^{-4}$ after $14$ evaluations, and no task diverges: after $25$ evaluations the largest relative loss over all tasks is $2.9\times10^{-6}$, $4.4\times10^{-7}$, and $4.1\times10^{-6}$.

\paragraph{Softmax Transformers in place of the whole proposer.}
We also train a softmax Transformer that replaces the whole proposer and predicts the update directly, with the architecture above and four layers, about $2\times10^5$ parameters. In round $t$ it reads $t$ history tokens and a query token, each with $51$ coordinates. History token $i<t$ holds a one-hot position code, the inner products $\ip{E_i}{E_j}$ for $j<t$, and $-\ip{E_i}{y^{(t-1)}}$, all divided by $\norm{y^{(t-1)}}^2+\sum_j\norm{E_j}^2$; these are the features read by the feedback-reading keys of \cref{app:feedbackkeys}. Token $t$, which stands for $g_{t-1}$, holds only its position code, because its effect has not been observed, and the query token holds a flag. Each history token outputs a scalar, the coefficient of its direction among $\Delta_1,\ldots,\Delta_{t-1},g_{t-1}$, so the update lies in the same class as that of the layer in \cref{fig:proposer}, with coefficients that may depend on the traces of the task. The rounds are trained one after another, each from a new initialization with the earlier rounds frozen, on $8000$ or $50{,}000$ tasks, by Adam for $6000$ steps per round with batch size $2048$, peak learning rate $10^{-3}$, $200$ warmup steps, cosine decay to $1\%$, and gradient clipping at norm $1$. The loss is the trace-predicted loss of the round, averaged over the tasks and divided by $\RR_{t-1}$, the objective of the layer in \cref{fig:proposer}. The network is run with or without the exact step size along its update: after $\theta_{t-1}+\Delta_t$ is executed, the trace gives $E_t=p(\Delta_t)$, the step is $z=\ip{y^{(t-1)}}{E_t}/\norm{E_t}^2$, and the handed-over harness is $\theta_{t-1}+z\Delta_t$, whose loss follows from the trace. This uses no further evaluation, so the counts are comparable with those above; executing the handed-over harness changes its loss by a relative $5\times10^{-15}$ at most. \Cref{tab:softmax} reports the $1000$ test tasks of panels (b) and (c).

Without the step size the loop is unstable. With $8000$ training tasks, about $7\%$ of the test tasks end above the empty harness, the loss rises from one round to the next in $1435$ of the $25{,}000$ pairs of a round and a task, and after $25$ evaluations the average loss is about $10^{15}$ times that of the empty harness, although the median gap is $6.7\times10^{-6}$. More training tasks reduce this but do not remove it: with $50{,}000$ tasks the average is $4.5\times10^{-4}$, two orders of magnitude above the median, and one task ends above the empty harness. With the step size no loss rises, the ratio of summed losses is close to the median ($4.4\times10^{-6}$ against $3.9\times10^{-6}$ with $8000$ tasks), and the number of training tasks hardly matters. The stabilized Transformer reaches $10^{-4}$ after $17$ evaluations, against $19$ for the trained loop and also $19$ for the loop with one added layer. That loop uses the two step sizes of \cref{rem:refinescope} and the Transformer one, and for $L=1$ the second step size absorbs the scalar readout, so the comparison is between complete procedures and does not separate the network from the step sizes. Its median gap after $25$ evaluations is about half that of the trained loop; its rate stays linear, and after $25$ evaluations it is four orders of magnitude above the loop with $L=16$ refinement layers. The Transformer of \cref{fig:refinement}c differs from it in its inputs, in starting from the gradient direction, in its per-task normalized loss, and in its warm start across rounds; we did not separate these factors. Among the references, the trained loop has no per-task step size, and its loss rises in $239$ pairs, on $171$ tasks and by at most $2.3\times10^{-3}\,\Fo(0)$: \cref{thm:training} bounds the risk, not the loss of each task. With $L=16$ the four rises are at most $6\times10^{-12}\,\Fo(0)$.

\begin{table}[ht]
\centering\small
\caption{Four-layer softmax Transformers in place of the whole proposer, on the $1000$ test tasks of \cref{fig:refinement}b, with three references. Columns: number of evaluations after which the median gap first falls below $10^{-4}$; median gap, ratio of summed losses to those of the empty harness, and largest gap of a single task after $25$ evaluations; number of pairs of a round and a task, out of $25{,}000$, in which the loss rises by more than a relative $10^{-9}$.}\label{tab:softmax}
\begin{tabular}{lccccc}
\hline
 & evaluations & median & average & worst task & rises\\
\hline
$8000$ tasks, no step size & $18$ & $6.7\times10^{-6}$ & $10^{15}$ & $10^{18}$ & $1435$\\
$50{,}000$ tasks, no step size & $18$ & $6.0\times10^{-6}$ & $4.5\times10^{-4}$ & $1.1$ & $276$\\
$8000$ tasks, exact step size & $17$ & $3.9\times10^{-6}$ & $4.4\times10^{-6}$ & $4.3\times10^{-5}$ & $0$\\
$50{,}000$ tasks, exact step size & $17$ & $3.8\times10^{-6}$ & $4.2\times10^{-6}$ & $4.4\times10^{-5}$ & $0$\\
\hline
Trained loop (\cref{thm:training}) & $19$ & $8.6\times10^{-6}$ & $8.7\times10^{-6}$ & $6.1\times10^{-5}$ & $239$\\
With $L=16$ layers (\cref{thm:refinement}) & $14$ & $3.9\times10^{-10}$ & $5.8\times10^{-9}$ & $4.4\times10^{-7}$ & $4$\\
Softmax Transformer of \cref{fig:refinement}c & $14$ & $2.7\times10^{-10}$ & $5.4\times10^{-9}$ & $4.4\times10^{-7}$ & $0$\\
\hline
\end{tabular}
\end{table}

\paragraph{Shift.}
In \cref{fig:refinement}d the task family is the one above with the eigenvalues of $\Sig\Gamma$ equal to $1$, $\kappa$, and $d-2$ log-uniform draws between them, for $\kappa\in\{3,10,30,100,300,1000\}$, at $d=n=32$ with the same executor; the point $\kappa=100$ is the run of panel (b). A loop is trained for each $\kappa$ as above, with its own $8000$ training tasks and $1000$ test tasks, for $T=16$, $25$, $25$, $25$, $45$, and $60$ rounds, without restarts and with $L=16$ readouts per round for the loop with added layers; Chebyshev iteration is run on the same test tasks for up to $120$ evaluations. The figure shows medians over the test tasks of the ratio $\Fo(\theta)/\Fo(0)$: for the harness $\theta=s_1$ without optimization, and after $10$ evaluations for the trained loop and for the loop with $L=16$ added layers, whose handed-over harness is scored as above. With more evaluations the points at $\kappa=3$ and $10$ fall below $10^{-12}$, outside the range of the figure. \Cref{tab:shift} lists these medians and the number of evaluations after which the median gap first falls below $10^{-4}$. At $\kappa=1000$ the count of the trained loop is close to the threshold: its median gap is $1.05\times10^{-4}$ after $42$ evaluations. The case $\kappa=1$ is not shown: the harness without optimization then has zero loss, as in part~1 of \cref{thm:shift}. At $\kappa=100$ the ratio of summed losses, $\sum_\omega\Fo(s_1)/\sum_\omega\Fo(0)$, is $4.1\times10^3$, against the median $3.8\times10^3$.

\begin{table}[ht]
\centering\small
\caption{Shift experiment of \cref{fig:refinement}d. Top: median over $1000$ new tasks of the loss relative to the empty harness. Bottom: number of evaluations after which the median gap first falls below $10^{-4}$.}\label{tab:shift}
\begin{tabular}{lcccccc}
\hline
$\kappa$ & $3$ & $10$ & $30$ & $100$ & $300$ & $1000$\\
\hline
No optimization & $1.4$ & $29$ & $3.1\times10^{2}$ & $3.8\times10^{3}$ & $3.6\times10^{4}$ & $4.0\times10^{5}$\\
Trained loop, $10$ evaluations & $6.2\times10^{-12}$ & $2.0\times10^{-6}$ & $2.8\times10^{-4}$ & $2.5\times10^{-3}$ & $5.1\times10^{-3}$ & $6.6\times10^{-3}$\\
With $L=16$ layers, $10$ evaluations & $1.6\times10^{-12}$ & $5.3\times10^{-7}$ & $9.0\times10^{-5}$ & $1.1\times10^{-3}$ & $2.3\times10^{-3}$ & $3.0\times10^{-3}$\\
\hline
Trained loop & $4$ & $7$ & $12$ & $19$ & $29$ & $43$\\
With $L=16$ layers & $4$ & $7$ & $10$ & $14$ & $17$ & $20$\\
Task-adaptive optimum & $4$ & $7$ & $10$ & $14$ & $17$ & $19$\\
Chebyshev iteration & $4$ & $8$ & $14$ & $26$ & $44$ & $80$\\
\hline
\end{tabular}
\end{table}

\par\bigskip
\noindent\begin{minipage}{\textwidth}
\paragraph{Transfer.}
Every trained weight acts on quantities of size $t$, so the loop trained at $d=64$ runs unchanged at $d=128$, and nothing is refitted there. It runs on $1000$ new tasks at $d=128$ with a new executor (\cref{fig:transfer}). The median gap first falls below $10^{-4}$ after $25$ evaluations for Chebyshev iteration, $19$ without added layers, and $18$ with $L=16$ and for the task-adaptive optimum; at $d=64$ the counts are $25$, $19$, $17$, and $17$.

\par\medskip
\centering\captionsetup{type=figure}
\includegraphics[width=0.5\textwidth]{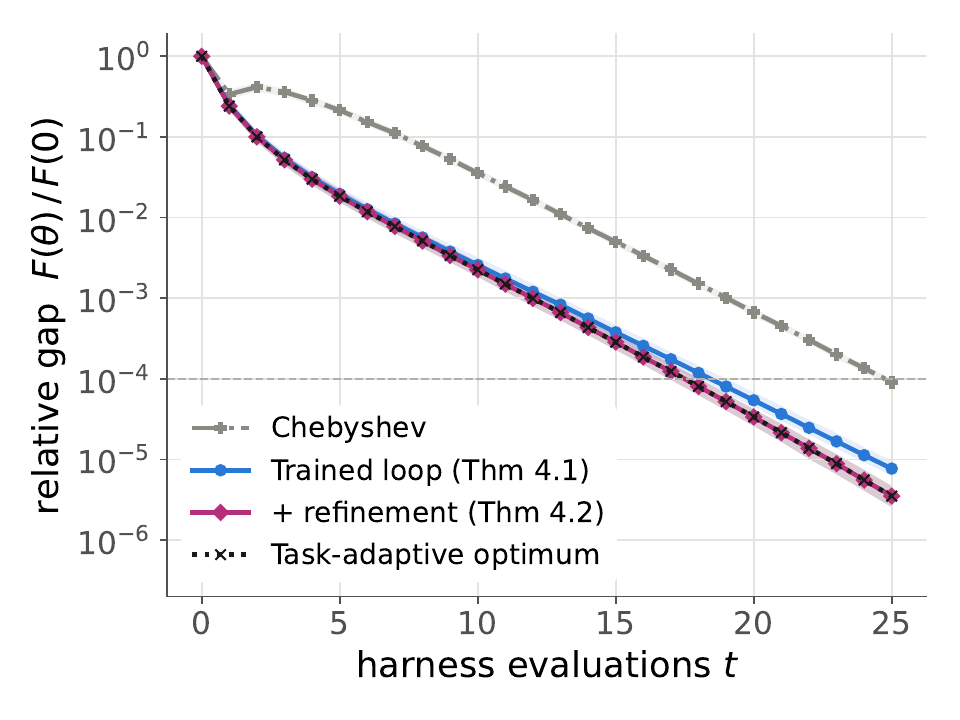}
\caption{Transfer. The loop trained at $d=64$, run unchanged on $1000$ new tasks at $d=128$ with a new executor: median relative gap and interquartile range, with $L=16$ refinement layers per round and the step sizes of \cref{rem:refinescope}. Chebyshev iteration is told the spectral interval, and the dashed line marks $10^{-4}$.}\label{fig:transfer}
\end{minipage}

\end{document}